\documentclass[letterpaper,journal]{IEEEtran}
\usepackage{pifont}

\newcommand{\cmark}{\ding{51}}  
\newcommand{\xmark}{\ding{55}}  
\usepackage{xcolor}

\usepackage{pifont}

\renewcommand{\cmark}{\textcolor{green!60!black}{\ding{51}}}
\renewcommand{\xmark}{\textcolor{red!85!black}{\ding{55}}}

\newcommand{\rev}[1]{#1}
\usepackage[
    colorlinks=true,
    linkcolor=black,
    citecolor=black,
    urlcolor=blue
]{hyperref}

\usepackage{booktabs}
\usepackage{multirow}
\usepackage{amsmath,amsfonts}
\usepackage{algorithmic}
\usepackage{algorithm}
\usepackage{array}
\usepackage[caption=false,font=normalsize,labelfont=sf,textfont=sf]{subfig}
\usepackage{textcomp}
\usepackage{stfloats}
\usepackage{url}
\usepackage{verbatim}
\usepackage{graphicx}
\usepackage{cite}
\begin{document}

\title{InfoGainVLA: Maximizing Visual Information Gain through Action Guided Multi-View Sparsification}

\author{
    Wei Yao$^{1}$,
    Jing Xia$^{1}$,
    Ziwei Wang$^{2}$,
    Chuyao Wang$^{2}$,
    and Shiyan Hu$^{1,*}$

    \thanks{$^{1}$The University of Hong Kong, 
    Hong Kong SAR, China.}

    \thanks{$^{2}$City St George's, University of London,
    London, UK.}
    
     \thanks{$^{*}$Corresponding author}
}

\maketitle

\begin{abstract}
Vision-language-action (VLA) models have been widely adopted
for robotic manipulation, yet processing large numbers of visual
tokens incurs substantial computational overhead.
Visual token pruning offers a promising approach to improving
inference efficiency.
\rev{Beyond reducing token count, efficient VLA inference
requires maximizing information gain for action prediction
under constrained visual token budgets.}
In this paper, we introduce InfoGainVLA, an action guided multi-view sparsification framework that adaptively
exploits visual information across camera views.
With the VLA backbone frozen, a lightweight Action Guided Token Prioritizer (AGTP) with only 0.725M trainable parameters jointly prioritizes action relevant tokens across views to exploit complementary visual information under a shared budget.
\rev{To effectively learn and exploit token information
utility,} AGTP is trained through differentiable attention
gating for soft-to-hard alignment and optimized with
ground-truth priority to prioritize accurate action prediction
while preserving complementary teacher guidance.
On LIBERO, InfoGainVLA slightly outperforms the
dense OpenVLA-OFT baseline with only 25\% of the original
visual tokens. It maintains a 95.9\% average success rate
at 87.5\% pruning while achieving a 1.89$\times$ inference
speedup.
InfoGainVLA further achieves the highest average
success rates and inference speedups among the evaluated
pruning methods on StarVLA-$\alpha$ and $\pi_{0.5}$.
Real-world experiments on the Franka FR3 demonstrate
a 1.87$\times$ inference speedup on NVIDIA Jetson Thor with comparable manipulation performance.

\begin{IEEEkeywords}
Vision-Language-Action Models, Visual Token Pruning,
Action Guided Multi-View Sparsification, Robotic Manipulation.
\end{IEEEkeywords}
\end{abstract}

\section{Introduction}

\IEEEPARstart{V}ision-Language-Action (VLA) models enable
robotic manipulation by translating visual observations and
language instructions into executable actions
\cite{kim2025openvla,black2025pi0,brohan2023rt1,ghosh2024octo}.
Efficient robotic control requires both accurate action prediction
and timely policy inference.
While visual tokens provide essential information for action
prediction, their processing incurs substantial computational
overhead \cite{yang2025visionzip,xing2025pyramiddrop}.
Visual token pruning offers a promising solution
\cite{wang2026specprune}. How can the visual tokens be fully exploited under aggressive pruning?

Existing visual token pruning methods primarily estimate
token importance through attention scores or visual feature
similarity
\cite{chen2024image,zhang2025sparsevlm},
but visual or semantic relevance does not necessarily reflect
a token's contribution to robotic action prediction
\cite{liu2025vlapruner}.
Recent VLA-specific approaches incorporate action related
information into token selection
\cite{liu2025vlapruner,du2026vlaacl,xing2026apsvla,moon2026actprune}.
Although these approaches improve token selection,
aggressive pruning still incurs substantial performance
degradation. \rev{This motivates a shift from token reduction to
maximizing information gain for action prediction
under constrained visual token budgets.}

\begin{figure}[!t]
    \centering
    \includegraphics[width=\columnwidth]{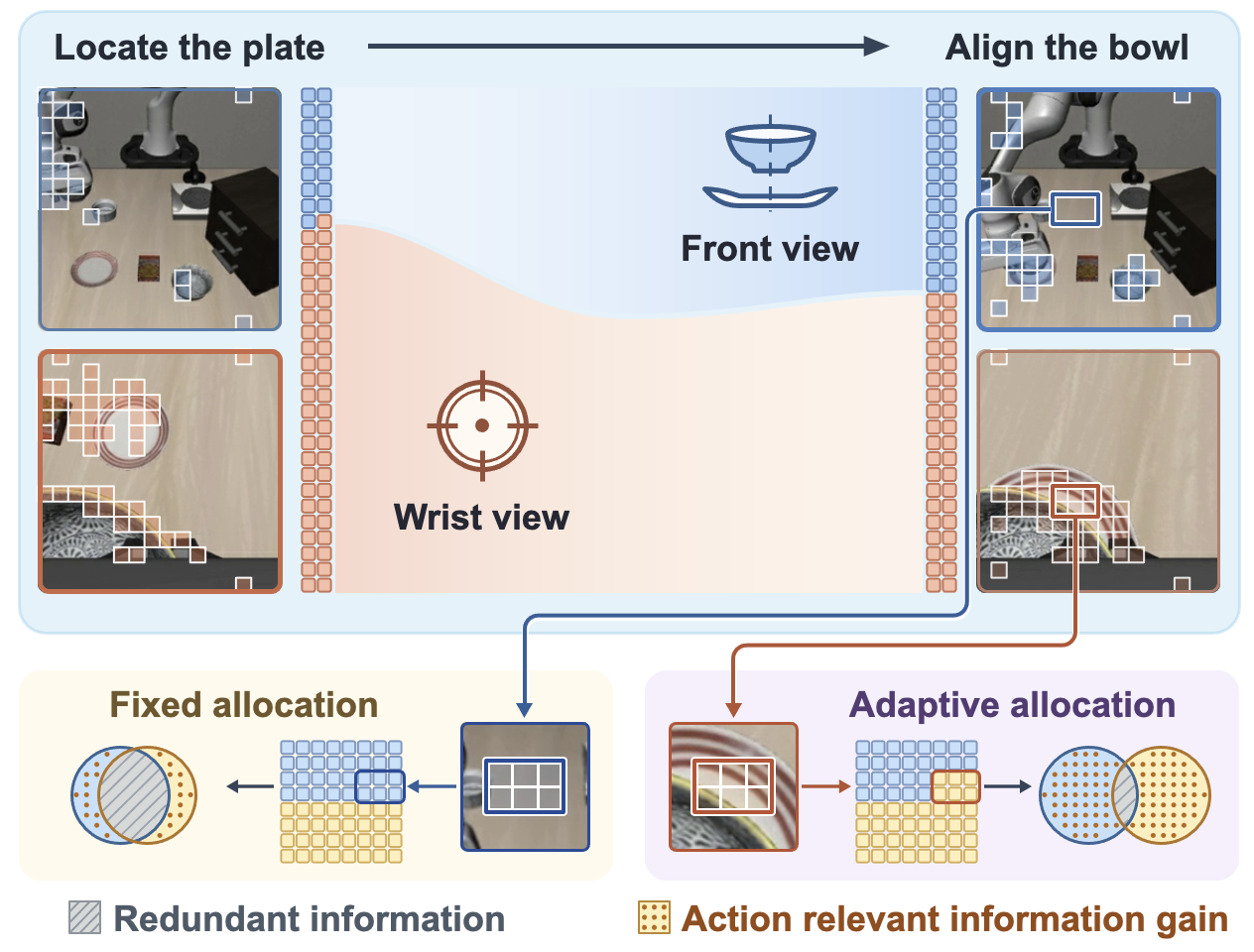}
    \caption{The information utility of visual tokens varies across views and manipulation stages. Under the same visual token budget, adaptive allocation can reduce redundant observations and retain complementary cues that provide greater information gain for action prediction.}
    \label{fig:motivation}
    \vspace{-2pt}
\end{figure}

\rev{In multi-view robotic manipulation, the information
gain from visual tokens varies across camera views and
manipulation stages. As illustrated in Fig.~\ref{fig:motivation},
the wrist view provides valuable spatial cues for locating
the plate, whereas the front view becomes more informative
for bowl alignment as the plate becomes occluded in the
wrist view. Fixed per-view budgets may retain redundant
observations while discarding valuable complementary
information. This motivates adaptive allocation across views to maximize information gain under a shared visual token budget.} Moreover, maximizing the utility of retained visual information requires accurate estimation of token importance and faithful realization of learned token priorities during inference~\cite{du2026vlaacl,he2026diffprune}.

To this end, we propose InfoGainVLA, an action guided
multi-view sparsification framework designed to maximize
information utility under a shared visual token budget.
With the VLA backbone frozen, a lightweight Action
Guided Token Prioritizer (AGTP) with only 0.725M trainable
parameters integrates local spatial features and global
context to estimate token importance through action
supervision. \rev{Global Top-$K$ selection allows tokens from
different views to compete for the shared budget according
to their learned action relevance, thereby exploiting
complementary visual information.}
To translate learned token priorities into accurate action
prediction after pruning, we employ differentiable
attention gating that directly modulates token
contributions within attention without altering their
feature representations, enabling information utility
learning with soft-to-hard alignment. Furthermore,
GT-priority optimization removes conflicting teacher
gradient components and bounds auxiliary teacher
guidance to prioritize ground-truth action prediction.

Extensive experiments demonstrate the effectiveness
of InfoGainVLA in exploiting visual information under
constrained token budgets. On LIBERO with OpenVLA-OFT,
\rev{InfoGainVLA achieves a 97.0\% average success rate at
75\% pruning, outperforming VLA-Pruner by 2.5 percentage
points and slightly surpassing the dense baseline.
Even at 87.5\% pruning, InfoGainVLA maintains a
95.9\% average success rate while achieving a
1.89$\times$ inference speedup}
(Table~\ref{tab:openvla_main}).
Experiments on StarVLA-$\alpha$ and $\pi_{0.5}$
further validate its applicability across different
VLA architectures
(Table~\ref{tab:generalization}).
Finally, real-world experiments on the Franka FR3
demonstrate a 1.87$\times$ inference speedup on NVIDIA
Jetson Thor while maintaining comparable manipulation
performance
(Table~\ref{tab:real_world}).

The main contributions of this work are summarized as
follows:

\begin{itemize}

\item \rev{We propose InfoGainVLA, an action guided
multi-view sparsification framework that learns token
importance across camera views and employs global
Top-$K$ selection to exploit complementary information
and maximize information gain under a shared visual
token budget.}

\item \rev{We develop a differentiable attention gating
mechanism that directly modulates visual token
contributions within attention, enabling information
utility learning through action supervision while
aligning soft training with hard pruning.}

\item \rev{We introduce a GT-priority optimization
strategy that removes conflicting teacher gradient
components and bounds the auxiliary teacher gradient,
prioritizing ground-truth action prediction while
preserving complementary teacher guidance.}

\item \rev{Extensive experiments across three VLA
architectures demonstrate the benefits of effective visual
information utilization, maintaining comparable task
performance with a 1.89$\times$ inference speedup at
87.5\% pruning on OpenVLA-OFT. Real-world experiments
further validate its practical benefits on NVIDIA
Jetson Thor.}

\end{itemize}

\begin{figure*}[!t]
    \centering

    \includegraphics[width=0.7\textwidth]{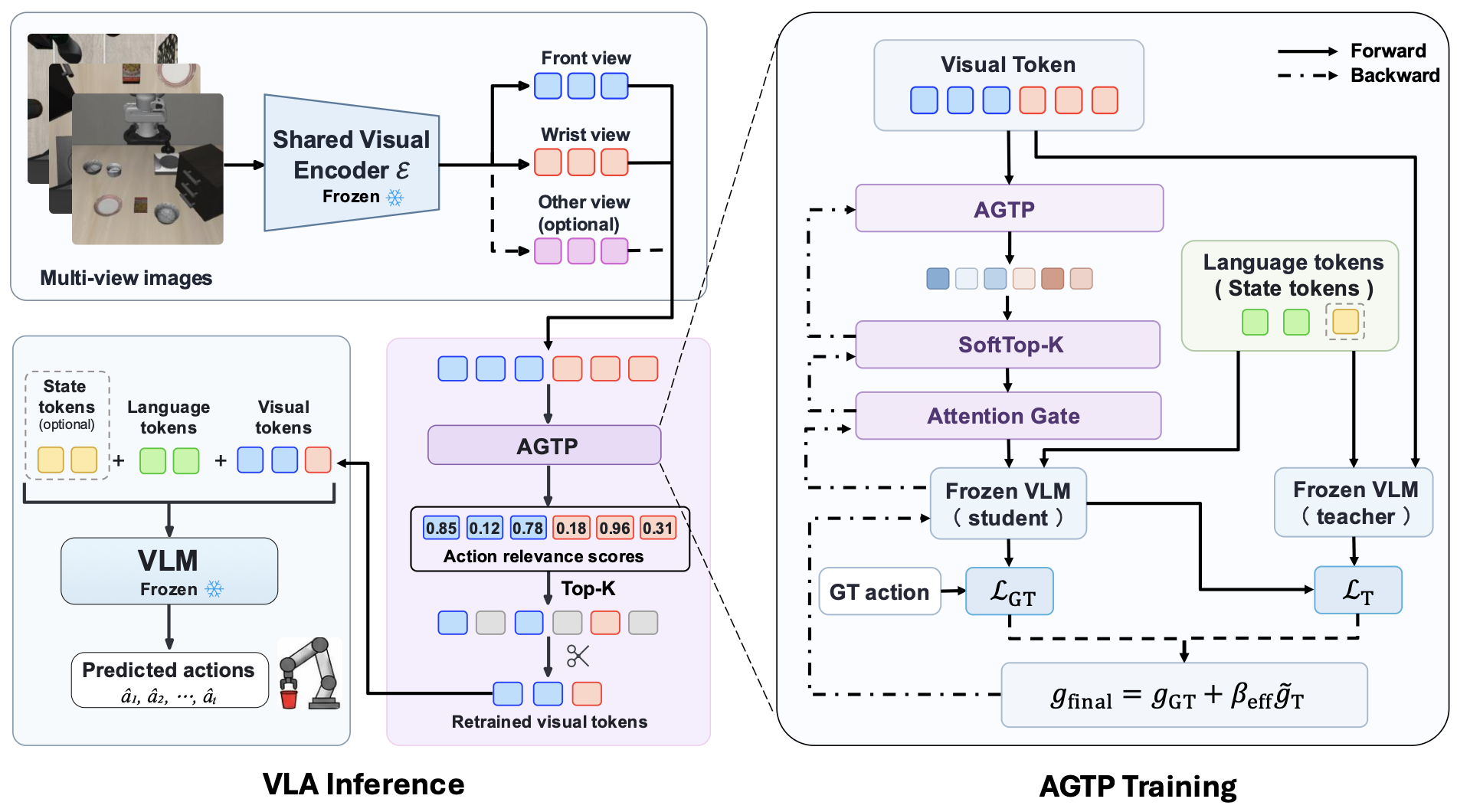}
    \caption{Overview of InfoGainVLA. AGTP learns token importance
through differentiable attention gating and GT-priority
optimization. Global Top-$K$ enables adaptive token
allocation across views during inference.}
    \label{fig:overview}
\end{figure*}
\section{Related Work}

\subsection{Vision-Language-Action Models for Robotic Manipulation}

Vision-Language-Action (VLA) models have emerged as a
key paradigm for robotic manipulation.
RT-2 pioneered the integration of pretrained vision-language
models with robotic control by representing actions as discrete
tokens \cite{zitkovich2023rt2}.
OpenVLA extends this paradigm through open-source
pretraining on diverse robotic demonstrations and OpenVLA-OFT
further improves manipulation performance and inference
efficiency through parallel decoding and action chunking
\cite{kim2025openvla,kim2025oft}.
Meanwhile, StarVLA-$\alpha$ employs spatially merged visual
tokens to obtain more compact visual representations
\cite{ye2026starvlaalpha}.
In a different direction, $\pi_0$ adopted flow matching for
continuous action generation, while $\pi_{0.5}$ enhanced
generalization across robotic tasks and environments through
heterogeneous co-training
\cite{black2025pi0,black2025pi05}.
Across these architectures, effectively utilizing visual
tokens remains essential for efficient action prediction.

\subsection{Visual Token Selection for Efficient VLA Inference}

Visual token pruning has been widely explored to improve
the inference efficiency of vision-language models
\cite{zhang2025vispruner}.
FastV and SparseVLM identify redundant tokens through
attention-based and cross-modal importance estimation
respectively
\cite{chen2024image,zhang2025sparsevlm}.
VLA-Cache exploits temporal redundancy through token reuse,
while SpecPrune-VLA integrates historical context with
layer-wise pruning
\cite{xu2025vlacache,wang2026specprune}.
EfficientVLA and FastVLA further incorporate task-related
information into token selection
\cite{yang2025efficientvla,xu2026fastvla}.
These approaches improve computational efficiency,
but reducing visual redundancy does not necessarily
preserve the information most valuable for action
prediction \cite{liu2025vlapruner}.

Recent studies have shifted toward action aware token
selection.
VLA-Pruner employs action related attention, while VLA-ACL
learns token importance through action consistency
supervision \cite{liu2025vlapruner,du2026vlaacl}.
Moreover, APS-VLA combines action supervision with future visual
feature prediction and ActPrune derives geometric pruning priors from
predicted robot actions \cite{xing2026apsvla,moon2026actprune}.
These methods establish a closer connection between
visual token selection and robotic control, but assigning fixed token budgets to individual views restricts the utilization of complementary visual
information across cameras.

Multi-view token pruning exploits cross-view redundancy
and complementarity.
Prune2Drive adaptively allocates token budgets across
cameras based on semantic and spatial relevance
\cite{xiong2026prune2drive}.
BFA++ estimates token importance both within and across
views through offline importance annotations and joint
VLA post-training \cite{li2026bfaplusplus}.
However, semantic and spatial relevance does not necessarily reflect the action related value of visual tokens, while
offline importance annotations and joint VLA post-training
introduce additional supervision and training requirements.
InfoGainVLA directly learns token importance from action
prediction errors, enabling effective utilization of
complementary visual information across views without
updating the VLA backbone.

Differentiable token selection provides a means of learning
pruning decisions through gradient-based optimization
\cite{rao2021dynamicvit,yin2022avit}.
LightVLA employs Gumbel-Softmax to approximate discrete
token selection \cite{jiang2025lightvla},
while DiffPrune introduces continuous information
throttling \cite{he2026diffprune}.
Although these approaches enable differentiable token
selection, discrepancies between soft training and hard
pruning can limit the effective utilization of learned
token preferences.
InfoGainVLA directly modulates token contributions within
the attention mechanism rather than altering their
feature representations, providing a closer approximation
to hard token removal.

\section{Methodology}

\subsection{Overview}
\label{sec:overview}

\rev{InfoGainVLA aims to maximize information gain for
action prediction under a shared visual token budget.}
As illustrated in Fig.~\ref{fig:overview}, InfoGainVLA
adopts a teacher-student framework with a shared frozen
VLA backbone. AGTP estimates token importance from
multi-view visual observations.
\rev{During training, differentiable attention gating enables information utility learning through action supervision},
while GT-priority optimization prioritizes ground-truth
with complementary teacher guidance.
During inference, global Top-$K$ selection adaptively
allocates tokens across views to exploit complementary
visual information.
The retained visual tokens are processed together with
language and optional state inputs to generate actions.

\subsection{\rev{Problem Formulation}}

\rev{Given multi-view visual tokens
$\mathbf X=\operatorname{Concat}_{v=1}^{V}\mathbf X^{(v)}$
and nonvisual conditioning inputs $C$, the objective is
to retain a subset of visual tokens that provides maximum
information gain for action prediction. We characterize
the information gain of a retained token set $\mathcal I$
using conditional mutual information:}

\begin{equation}
\begin{aligned}
\mathcal G(\mathcal I)
&= I(A^{GT};\mathbf X_{\mathcal I}\mid C)\\
&= H(A^{GT}\mid C)
-H(A^{GT}\mid\mathbf X_{\mathcal I},C),
\end{aligned}
\label{eq:information_gain}
\end{equation}

\rev{where $A^{GT}$ denotes the ground-truth action random
variable and $\mathbf X_{\mathcal I}$ denotes the retained
visual tokens. Under a shared visual token budget $K$,
the ideal selection objective is}

\begin{equation}
\color{black}
\mathcal I_K^*
=\arg\max_{\mathcal I:\,|\mathcal I|=K}
\mathcal G(\mathcal I).
\label{eq:information_objective}
\end{equation}

\rev{The marginal information gain of an additional token
$x_j$, with $j\notin\mathcal I$, is given by}

\begin{equation}
\color{black}
\Delta\mathcal G_j(\mathcal I)
=I(A^{GT};x_j\mid\mathbf X_{\mathcal I},C).
\label{eq:marginal_gain}
\end{equation}

\rev{This formulation emphasizes that token utility depends
on its complementary contribution to action prediction
rather than its individual visual relevance alone.
Instead of explicitly estimating mutual information,
InfoGainVLA learns a proxy for token utility through
action supervision.}

\subsection{Action Guided Token Prioritizer}
\label{sec:agtp}

\begin{figure}[!t]
    \centering
    \includegraphics[width=0.8\columnwidth]{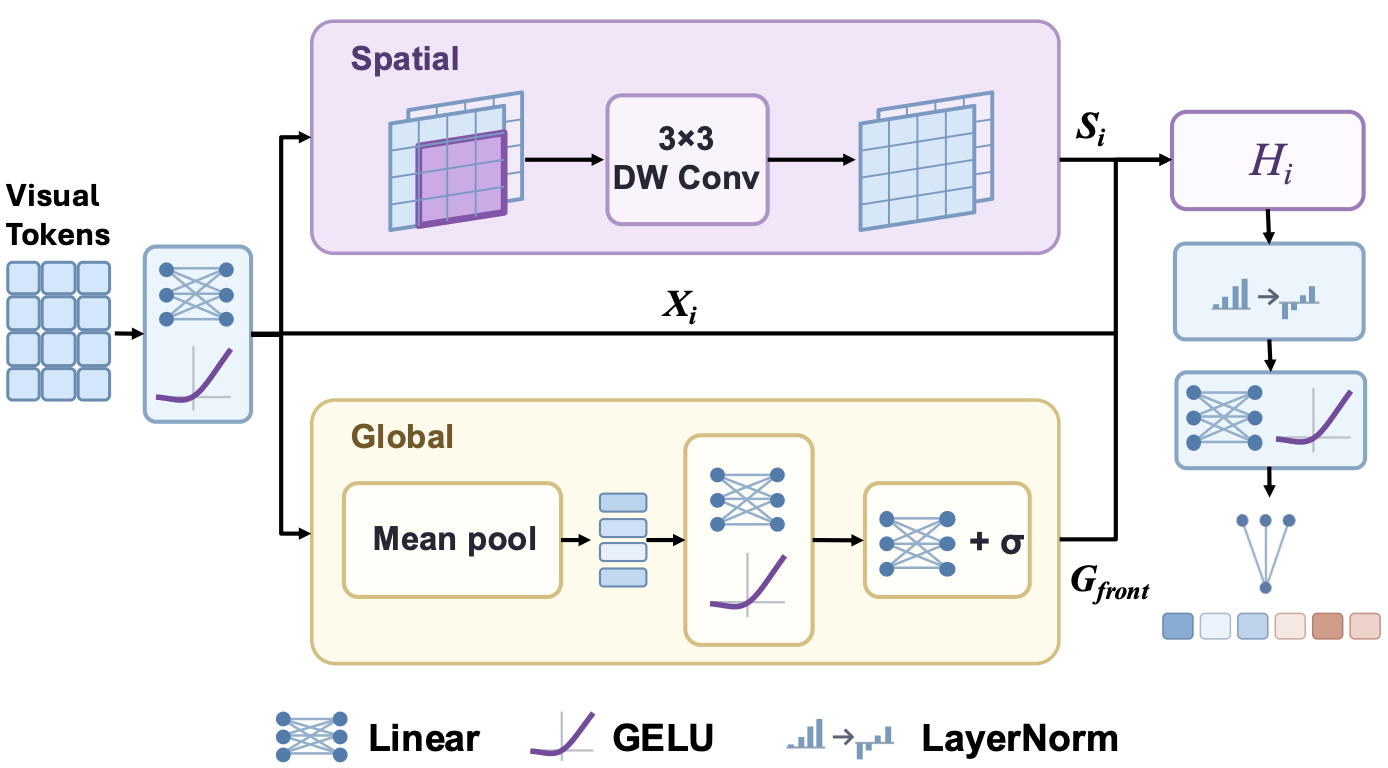}
    \caption{Architecture of the Action Guided Token Prioritizer (AGTP).}
    \label{fig:agtp_architecture}
\end{figure}
\rev{To approximate the information gain objective,}
AGTP learns token utility scores through action
supervision. As shown
in Fig.~\ref{fig:agtp_architecture}, AGTP employs a lightweight spatial-global architecture
to estimate action relevant token importance.
A $3\times3$ depthwise convolution captures local
spatial relationships, while global average pooling
and an MLP provide global context.
These features are fused with the original token
embeddings to learn token importance through
action level supervision.

Given the multi-view visual tokens $\mathbf X$,
the shared AGTP generates utility scores for each view,
which are concatenated for global selection:
\begin{equation}
\mathbf h =
\operatorname{Concat}_{v=1}^{V}
f_\phi(\mathbf X^{(v)}),
\end{equation}
$f_\phi$ denotes the shared AGTP and
$\mathbf h\in\mathbb R^N$ contains the learned utility
scores of $N$ visual tokens. Under the shared budget
$K$, global Top-$K$ selection maximizes the aggregate
utility scores:
\begin{equation}
\mathcal I_K=\operatorname{TopK}(\mathbf h,K)
=\arg\max_{|\mathcal I|=K}
\sum_{j\in\mathcal I}h_j.
\label{eq:global_topk}
\end{equation}

The resulting per-view allocation is given by
\begin{equation}
K_v=|\mathcal I_K\cap\mathcal V_v|,
\qquad
\sum_{v=1}^{V}K_v=K,
\end{equation}
$\mathcal V_v$ denotes the token indices of
view $v$ and $K_v$ is its retained token count.
The retained tokens preserve their original sequence
order during inference.
\rev{Global selection enables tokens from different
views to compete according to their learned utility,
adaptively allocating the shared budget to exploit
complementary visual information.}

\subsection{Differentiable Attention Gating}
\label{sec:attention_gating}

\begin{figure}[H]
    \centering
    \includegraphics[width=0.9\columnwidth]{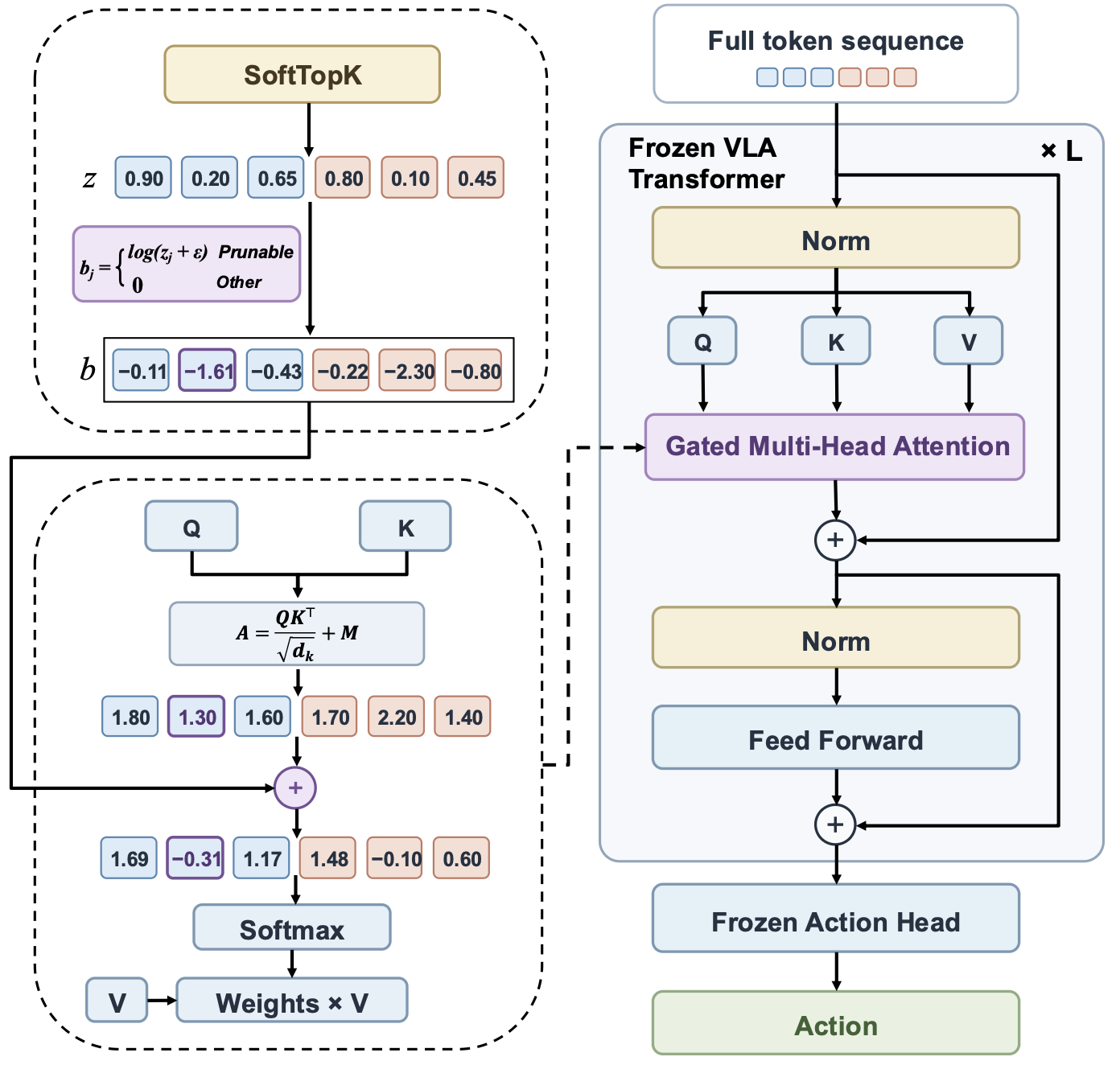}
    \caption{Differentiable attention gating via SoftTopK
and additive attention biases.}
    \label{fig:attention_gate}
\end{figure}

Discrete Top-$K$ selection prevents direct gradient-based
optimization of AGTP. \rev{To learn the information utility of visual tokens through action supervision,} we relax
hard selection into continuous weights
$\mathbf z=\operatorname{SoftTopK}(\mathbf h,K)$,
which are converted into additive attention biases, as shown in Fig.~\ref{fig:attention_gate}:
\begin{equation}
b_j=
\begin{cases}
\log(z_j+\epsilon), & j\in\mathcal{V},\\
0, & \mathrm{otherwise},
\end{cases}
\label{eq:gate_bias}
\end{equation}
$\mathcal{V}$ denotes prunable visual tokens
and $\epsilon$ ensures numerical stability.
The logarithmic transformation converts selection
weights into multiplicative factors before attention
normalization, directly modulating token contributions
without altering their input embeddings.

\noindent\textbf{Forward Alignment.}
Let $\alpha_{ij}^{0}$ denote the attention weights
before gating.
Gated attention and its binary limit are formulated as
\begin{equation}
\alpha_{ij}^{G}
=
\frac{\alpha_{ij}^{0}e^{b_j}}
{\sum_{\ell}\alpha_{i\ell}^{0}e^{b_\ell}}
\xrightarrow[\epsilon\to0]{\mathbf{z}\to\mathbf{m}}
\frac{m_j\alpha_{ij}^{0}}
{\sum_{\ell}m_\ell\alpha_{i\ell}^{0}}
=\alpha_{ij}^{H},
\label{eq:forward_alignment}
\end{equation}
$\mathbf{m}$ denotes the binary Top-$K$
mask, with non-prunable tokens assigned one.
For retained queries under identical attention
logits and masks, gated attention converges to
hard-pruned attention, bridging differentiable
training and discrete token pruning.

\noindent\textbf{Backward Differentiability.}
\rev{The local information utility of a visual token
can be characterized by its contribution to reducing
the ground-truth action prediction loss:}
\begin{equation}
\color{black}
u_j=-\frac{\partial\mathcal L_{\mathrm{GT}}}
{\partial z_j}.
\label{eq:local_utility}
\end{equation}
\rev{A higher utility indicates a greater local benefit
from increasing the token's contribution to attention.
Under the shared budget, reallocating weights from
lower-utility to higher-utility tokens can reduce
the action prediction loss to first order.}
Attention gating establishes a differentiable
path from action supervision to token importance
scores. By the chain rule,
\begin{equation}
\frac{\partial\mathcal{L}}{\partial h_l}
=
\sum_{j\in\mathcal{V}}
\frac{\partial\mathcal{L}}{\partial b_j}
\frac{1}{z_j+\epsilon}
\frac{\partial z_j}{\partial h_l},
\label{eq:gate_backward}
\end{equation}
Consequently, attention gating enables AGTP to
learn action related information utility through the frozen VLA backbone, with the optimization direction determined by the action supervision in
Sec.~\ref{sec:action_optimization}.

\subsection{Action Guided Optimization}
\label{sec:action_optimization}

\rev{Learning action related information utility requires
supervision that prioritizes accurate action prediction
rather than teacher imitation alone. Ground-truth
supervision serves as the primary optimization objective,
while dense teacher supervision provides complementary
guidance.}
Given the gated action $\hat{\mathbf{a}}^G$,
dense teacher action $\hat{\mathbf{a}}^D$, and
ground-truth action $\mathbf{a}^{GT}$, the objectives
are defined as
\begin{equation}
\mathcal{L}_{GT}
=\ell_1(\hat{\mathbf{a}}^G,\mathbf{a}^{GT}),
\quad
\mathcal{L}_{T}
=\ell_1(\hat{\mathbf{a}}^G,\hat{\mathbf{a}}^D),
\end{equation}
$\ell_1$ denotes the mean absolute error.
For flow-matching-based models such as $\pi_{0.5}$,
the same supervision is applied to the velocity
predictions of the frozen action expert:
\begin{equation}
\mathcal{L}_{GT}
=\ell_1(\mathbf{v}^{G},\mathbf{v}^{GT}),
\quad
\mathcal{L}_{T}
=\ell_1(\mathbf{v}^{G},\mathbf{v}^{D}),
\end{equation}
$\mathbf{v}^{G}$ and $\mathbf{v}^{D}$ denote
the gated and dense teacher velocity predictions,
and $\mathbf{v}^{GT}$ is the ground-truth
flow-matching velocity.
Both predictions share the same flow time and noise,
with losses computed over the $H$ executed action steps.

To prioritize ground-truth optimization, we compute
the gradients of the two objectives separately:
\begin{equation}
\mathbf{g}=\nabla_{\phi}\mathcal{L}_{GT},
\qquad
\mathbf{t}=\nabla_{\phi}\mathcal{L}_{T},
\end{equation}
$\phi$ denotes the trainable AGTP parameters.
Following the principle of gradient surgery
\cite{yu2020gradient}, we remove only the conflicting
component of the teacher gradient for
$\|\mathbf{g}\|_2>0$:
\begin{equation}
\tilde{\mathbf{t}}=\mathbf{t}-\gamma\mathbf{g},
\qquad
\gamma=
\frac{\min(0,\mathbf{g}^{\top}\mathbf{t})}
{\|\mathbf{g}\|_2^2}.
\end{equation}
This ensures $\mathbf{g}^{\top}\tilde{\mathbf{t}}\geq0$,
while leaving the ground-truth gradient unchanged.

To prevent teacher guidance from dominating
optimization, its magnitude is further constrained
relative to the ground-truth gradient:
\begin{equation}
\beta_{\mathrm{eff}}
=
\min\left(
\beta,
\frac{c\|\mathbf{g}\|_2}
{\|\tilde{\mathbf{t}}\|_2}
\right),
\quad
\mathbf{g}_{\mathrm{final}}
=
\mathbf{g}
+\beta_{\mathrm{eff}}\tilde{\mathbf{t}}.
\end{equation}
$\beta\geq0$ controls teacher guidance and
$c\geq0$ bounds its relative magnitude.
Zero-norm cases contribute no auxiliary update.
The resulting gradient satisfies
\begin{equation}
\mathbf{g}^{\top}\mathbf{g}_{\mathrm{final}}
\geq\|\mathbf{g}\|_2^2,
\quad
\|\beta_{\mathrm{eff}}\tilde{\mathbf{t}}\|_2
\leq c\|\mathbf{g}\|_2.
\label{eq:gt_priority_property}
\end{equation}
At differentiable points with $\mathbf{g}\neq0$,
$-\mathbf{g}_{\mathrm{final}}$ is a first-order descent
direction for the ground-truth objective, \rev{guiding token utility
learning toward accurate action prediction while
preserving complementary teacher knowledge.}

\section{Experiments}
\begin{table*}[!t]
\centering
\caption{Comparison of visual token pruning methods on
LIBERO using OpenVLA-OFT.
$P$ denotes the pruning ratio and ``--'' indicates
variable token counts.
Best results among pruning methods are highlighted in bold.}
\label{tab:openvla_main}

\footnotesize
\footnotesize
\renewcommand{\arraystretch}{1.00}
\setlength{\tabcolsep}{3pt}

\setlength{\aboverulesep}{0.3ex}
\setlength{\belowrulesep}{0.4ex}

\begin{tabular*}{0.9\textwidth}{
@{\extracolsep{\fill}}
l c c c c c c c c c
@{}
}

\toprule

\multirow{2}{*}{
    \raisebox{-0.6ex}{Method}
} &

\multirow{2}{*}{
    \raisebox{-0.6ex}{
        \shortstack[c]{Visual\\Tokens}
    }
} &

\multicolumn{5}{c}{Success Rate $\uparrow$} &

\multirow{2}{*}{
    \raisebox{-0.6ex}{
        \shortstack[c]{LLM\\TFLOPs $\downarrow$}
    }
} &

\multirow{2}{*}{
    \raisebox{-0.6ex}{
        \shortstack[c]{E2E\\Latency (ms) $\downarrow$}
    }
} &

\multirow{2}{*}{
    \raisebox{-0.6ex}{Speedup}
} \\

\cmidrule(lr){3-7}

& & Spatial & Object & Goal & Long & Average & & & \\

\midrule

OpenVLA-OFT
& 512 & 97.6 & 97.5 & 97.6 & 94.4
& 96.8 & 3.998 & 86.96 & 1.00 \\

+ FastV
& 256 & 94.2 & 96.3 & 93.1 & 86.8
& 92.6 & 2.269 & 57.08 & 1.52$\times$ \\

+ SparseVLM
& 256 & 97.1 & 93.8 & 96.9 & 93.2
& 95.3 & 2.377 & 62.35 & 1.39$\times$ \\

+ VLA-Cache
& -- & 97.5 & 92.5 & \textbf{97.8} & 90.4
& 94.6 & 3.057 & 82.46 & 1.05$\times$ \\

+ FastVLA
& -- & 97.4 & 96.6 & 95.5 & 92.9
& 95.6 & 1.607 & 53.61 & 1.62$\times$ \\

+ SpecPrune-VLA
& -- & 96.3 & 96.7 & 94.7 & 93.2
& 95.2 & 1.715 & 62.98 & 1.38$\times$ \\

+ VLA-Pruner
& 128 & 96.8 & 95.4 & 95.0 & 90.8
& 94.5 & 1.398 & 63.94 & 1.36$\times$ \\

+ DivPrune
& 128 & 98.6 & \textbf{98.4} & 94.3 & 92.1
& 95.9 & 1.402 & 60.05 & 1.45$\times$ \\

+ VLA-ACL
& 128 & 98.3 & 98.0 & 97.1 & \textbf{94.4}
& \textbf{97.0} & 1.402 & 49.01 & 1.77$\times$ \\

+ VLA-ACL
& 64 & 97.5 & \textbf{98.4} & 97.0 & 87.2
& 95.0 & 1.001 & 47.66 & 1.82$\times$ \\

\midrule

+ Ours ($P=75\%$)
& 128 & \textbf{98.9} & 97.9 & 97.6 & 93.7
& \textbf{97.0} & 1.402 & 48.73 & 1.78$\times$ \\

+ Ours ($P=81.25\%$)
& 96 & 98.8 & 97.4 & 97.4 & 92.8
& 96.6 & 1.215 & 47.36 & 1.84$\times$ \\

+ Ours ($P=87.5\%$)
& 64 & 98.3 & 98.1 & 96.6 & 90.4
& 95.9 & 1.001 & 46.03 & 1.89$\times$ \\

+ Ours ($P=90.625\%$)
& 48 & 98.1 & 96.0 & 96.6 & 79.0
& 92.4 & 0.894 & 45.14 & 1.93$\times$ \\

+ Ours ($P=93.75\%$)
& 32 & 97.2 & 74.5 & 96.5 & 70.2
& 84.6 & \textbf{0.787} & \textbf{39.10}
& \textbf{2.22$\times$} \\

\bottomrule

\end{tabular*}
\end{table*}
   \begin{figure*}[!t]
    \centering
    \includegraphics[width=0.99\textwidth]
    {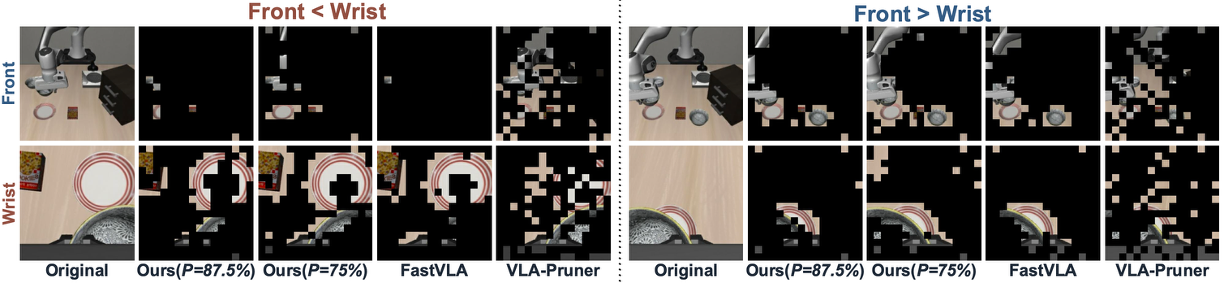}
    \caption{Visualization of multi-view token selection
    for the bowl-to-plate placement task in LIBERO-Spatial.
    InfoGainVLA is compared with dynamic FastVLA and
    fixed per-view VLA-Pruner.
    Black regions indicate pruned tokens.}
    \label{fig:token_visualization}
\end{figure*}

\subsection{Experimental Setup}
\label{sec:experimental_setup}

\noindent\textbf{Benchmarks and Models.}
Experiments are conducted on four LIBERO task suites
\cite{liu2023libero}: Spatial, Object, Goal, and Long10,
each consisting of 10 manipulation tasks.
OpenVLA-OFT \cite{kim2025oft} serves as the primary
backbone for comparison with existing pruning methods,
while StarVLA-$\alpha$ \cite{ye2026starvlaalpha}
and $\pi_{0.5}$ \cite{black2025pi05} are used to
evaluate cross-architecture generalization.
OpenVLA-OFT and StarVLA-$\alpha$ are evaluated on
an NVIDIA RTX 5090 GPU, while $\pi_{0.5}$ is
evaluated on an RTX 5080 GPU.

\noindent\textbf{Real-World Setup.}
We use OpenVLA-OFT fine-tuned on real-world demonstrations
as the dense baseline.
Fine-tuning is performed on an NVIDIA H100 GPU using
data collected with the Franka Research 3 (FR3) robot.
InfoGainVLA is applied to the same policy with its
backbone frozen.
Both methods are deployed on NVIDIA Jetson Thor
with front and wrist RGB observations from two Intel RealSense D455f cameras.
The four manipulation tasks illustrated in
Fig.~\ref{fig:real_world_tasks} are evaluated with
40 trials per task for each method.

\noindent\textbf{Training Protocols.}
AGTP contains only 0.725M trainable parameters.
Each AGTP is trained for 2,000 steps with a
batch size of 8, using AdamW and an initial
learning rate of $1\times10^{-4}$ with gradual decay.
Moreover, all training uses FP16 precision and
the SoftTopK temperature is annealed in stages
from 2.0 to 0.1, with $\beta=0.3$ and $c=0.5$
for GT-priority optimization.
For each fixed-budget configuration,
AGTP is trained with the target inference budget
($K^t=K^e$).
We consider $K\in\{128,96,64,48,32\}$ for OpenVLA-OFT,
$K=32$ for StarVLA-$\alpha$, and $K=128$
for $\pi_{0.5}$.

\noindent\textbf{Evaluation Metrics.}
Each method is evaluated on 500 episodes per LIBERO
suite for each of three random seeds, totaling 6,000
episodes per configuration.
Success rates are averaged across the seeds.
Four metrics are used to evaluate task performance
and computational efficiency:

\begin{itemize}

    \item \textbf{Success Rate (SR):}
    The percentage of successfully completed
    manipulation episodes, averaged across the
    four LIBERO suites or real-world tasks.

    \item \textbf{LLM FLOPs:}
    The computational cost of the language model
    per policy inference, expressed in TFLOPs.

    \item \textbf{E2E Latency:}
    The end-to-end policy inference time, including
    token selection overhead, measured in milliseconds.

    \item \textbf{Speedup:}
    The ratio of dense-model E2E latency to
    pruned-model E2E latency on the same hardware.

\end{itemize}

\subsection{Main Experiments}
\label{sec:main_experiments}
\noindent\textbf{Comparison Methods.}
InfoGainVLA is compared with the dense OpenVLA-OFT
baseline and three categories of efficient inference
methods: (1) visual relevance and diversity-based
selection, including FastV \cite{chen2024image},
SparseVLM \cite{zhang2025sparsevlm}, and
DivPrune \cite{alvar2025divprunediversitybasedvisualtoken};
(2) temporal redundancy reduction, including
VLA-Cache \cite{xu2025vlacache} and
FastVLA \cite{xu2026fastvla};
(3) action aware token pruning, including
SpecPrune-VLA \cite{wang2026specprune},
VLA-Pruner \cite{liu2025vlapruner}, and
VLA-ACL \cite{du2026vlaacl}.

\noindent\textbf{Results on OpenVLA-OFT.}
As shown in Table~\ref{tab:openvla_main}, InfoGainVLA achieves a favorable
balance between task performance and inference efficiency
across a wide range of pruning ratios.
\rev{Retaining only 25\% of the visual tokens,
InfoGainVLA achieves a 97.0\% average success rate,
outperforming VLA-Pruner by 2.5 percentage points
and slightly surpassing the dense baseline.
With one-eighth of the original visual tokens,
InfoGainVLA maintains a 95.9\% average success rate
with a $1.89\times$ inference speedup, outperforming
VLA-ACL by 0.9 percentage points under the same budget.
Notably, InfoGainVLA surpasses VLA-Pruner using only
half its visual tokens, demonstrating more effective
utilization of visual information under aggressive
pruning.}

\noindent\textbf{Visual Analysis.}
Fig.~\ref{fig:token_visualization} illustrates how
InfoGainVLA exploits complementary visual information
across views during bowl-to-plate placement,
compared with VLA-Pruner and FastVLA
\cite{liu2025vlapruner,xu2026fastvla}.
During transfer, the wrist view provides clearer
spatial cues about the bowl and plate.
As the bowl approaches and occludes the plate
in the wrist view, InfoGainVLA shifts its token
allocation toward the front view, where their
relative height and alignment are more clearly
visible.
Unlike the fixed per-view budgets of VLA-Pruner,
InfoGainVLA adapts its allocation to changing visual
demands.
During transfer, while both InfoGainVLA and FastVLA
prioritize the wrist view, InfoGainVLA also retains
relevant front-view regions, making effective use
of complementary spatial information.
These patterns are consistent across both pruning
ratios, illustrating how action guided selection
exploits complementary information rather than
merely reducing visual redundancy under a fixed
global token budget.

\begin{table*}[!t]
\centering
\caption{Generalization results on LIBERO using
StarVLA-$\alpha$ \cite{ye2026starvlaalpha} on RTX 5090
and $\pi_{0.5}$ \cite{black2025pi05} on RTX 5080.
}
\label{tab:generalization}

\footnotesize
\renewcommand{\arraystretch}{1.00}
\setlength{\tabcolsep}{3pt}
\setlength{\aboverulesep}{0.3ex}
\setlength{\belowrulesep}{0.4ex}

\begin{tabular*}{0.9\textwidth}{
@{\extracolsep{\fill}}
l c c c c c c c c c
@{}
}

\toprule
\multirow{2}{*}{\raisebox{-0.6ex}{Method}} &
\multirow{2}{*}{\raisebox{-0.6ex}{Visual Tokens}} &
\multicolumn{5}{c}{Success Rate $\uparrow$} &
\multirow{2}{*}{\raisebox{-0.6ex}{
\shortstack[c]{LLM\\TFLOPs $\downarrow$}}} &
\multirow{2}{*}{\raisebox{-0.6ex}{
\shortstack[c]{E2E\\Latency (ms) $\downarrow$}}} &
\multirow{2}{*}{\raisebox{-0.6ex}{Speedup}} \\

\cmidrule(lr){3-7}
& & Spatial & Object & Goal & Long & Average & & & \\
\midrule

StarVLA-$\alpha$
& 128 & 98.2 & 99.3 & 98.9 & 95.4
& 98.0 & 1.513 & 36.93 & 1.00 \\

+ FastV
& 32 & 90.2 & 96.5 & 86.4 & 66.9
& 85.0 & 0.917 & 33.65 & 1.10$\times$ \\

+ DivPrune
& 32 & 94.6 & 98.0 & 93.6 & 82.3
& 92.1 & \textbf{0.857} & 34.81 & 1.06$\times$ \\

+ VLA-Pruner
& 32 & 94.0 & \textbf{99.2} & 90.2 & 86.8
& 92.6 & 0.877 & 36.51 & 1.01$\times$ \\

+ Ours ($P=75\%$)
& 32 & \textbf{98.4} & \textbf{99.2}
& \textbf{96.7} & \textbf{95.3}
& \textbf{97.4} & \textbf{0.857}
& \textbf{31.39} & \textbf{1.18}$\times$ \\

\midrule

$\pi_{0.5}$
& 512 & 97.0 & 98.6 & 95.8 & 93.2
& 96.2 & 3.339 & 46.40 & 1.00 \\

+ FastV
& 128 & \textbf{95.1} & 98.7 & 91.6 & 91.5
& 94.2 & 2.006 & 33.25 & 1.40$\times$ \\

+ DivPrune
& 128 & 94.9 & 98.4 & 94.7 & \textbf{91.7}
& 94.9 & \textbf{1.820} & 31.12 & 1.49$\times$ \\

+ VLA-Pruner
& 128 & 92.6 & 98.4 & 91.4 & 89.5
& 93.0 & 1.997 & 34.85 & 1.33$\times$ \\

+ Ours ($P=75\%$)
& 128 & \textbf{95.1} & \textbf{99.3}
& \textbf{95.4} & 90.7
& \textbf{95.1} & \textbf{1.820}
& \textbf{28.71} &  \textbf{1.62}$\times$ \\

\bottomrule
\end{tabular*}
\end{table*}

\subsection{Generalization Experiments}
\label{sec:generalization_experiments}
\begin{table*}[!t]
\centering
\caption{Real-world manipulation results on the
Franka FR3 using fine-tuned OpenVLA-OFT.
Both methods are deployed on an NVIDIA Jetson Thor
platform, with 40 trials per task.}
\label{tab:real_world}

\footnotesize
\renewcommand{\arraystretch}{1.00}
\setlength{\tabcolsep}{3pt}
\setlength{\aboverulesep}{0.3ex}
\setlength{\belowrulesep}{0.4ex}

\begin{tabular*}{0.9\textwidth}{
@{\extracolsep{\fill}}
l c c c c c c c c c
@{}
}

\toprule

\multirow{2}{*}{
    \raisebox{-0.6ex}{Method}
} &

\multirow{2}{*}{
    \raisebox{-0.6ex}{Token}
} &

\multicolumn{5}{c}{Success Rate $\uparrow$} &

\multirow{2}{*}{
    \raisebox{-0.6ex}{
        \shortstack[c]{LLM\\TFLOPs $\downarrow$}
    }
} &

\multirow{2}{*}{
    \raisebox{-0.6ex}{
        \shortstack[c]{E2E\\Latency (ms) $\downarrow$}
    }
} &

\multirow{2}{*}{
    \raisebox{-0.6ex}{Speedup}
} \\

\cmidrule(lr){3-7}

& & Task 1 & Task 2 & Task 3 & Task 4 & Average & & & \\

\midrule

OpenVLA-OFT
& 512 & 90.0 & 82.5 & 87.5 & 75.0
& 83.8 & 3.966 & 350.48 & 1.00 \\

+ Ours ($P=75\%$)
& 128 & 85.0 & 82.5 & 90.0 & 70.0
& 81.9 & 1.374 & 187.84 & 1.87$\times$ \\

\bottomrule

\end{tabular*}
\end{table*}
\noindent\textbf{Results on StarVLA-$\alpha$.}
StarVLA-$\alpha$ provides a more challenging setting
for visual token pruning due to its compact,
spatially merged visual representations.
Despite the reduced initial visual token count,
InfoGainVLA achieves a 97.4\% average success rate
at $K=32$, only 0.6 percentage points below
the dense baseline and the highest among all
pruning methods in Table~\ref{tab:generalization}.
In addition, InfoGainVLA maintains 95.3\% success on
LIBERO-Long10 compared with 95.4\% for the dense model.
By contrast, the competing pruning methods exhibit
larger success-rate drops under the same token budget.
In terms of efficiency, InfoGainVLA reduces LLM computation
from 1.513 to 0.857 TFLOPs and E2E latency from
36.93 to 31.39 ms, achieving a 1.18$\times$ speedup.

\noindent\textbf{Results on $\pi_{0.5}$.}
To assess the generalizability of action guided token
utilization to flow-matching-based VLAs, we evaluate
InfoGainVLA on $\pi_{0.5}$ using a single AGTP shared
across all four LIBERO suites.
As shown in Table~\ref{tab:generalization},
InfoGainVLA achieves a 95.1\% average success rate
at a 75\% pruning ratio, the highest among
the pruning methods and only 1.1 percentage
points below the dense baseline.
It achieves 99.3\% and 95.4\% success rates
on LIBERO-Object and LIBERO-Goal respectively,
while DivPrune performs better on LIBERO-Long10.
InfoGainVLA also achieves the highest inference speedup of
1.62$\times$ among the evaluated pruning methods, reducing
LLM FLOPs by 45.5\% and E2E latency to 28.71 ms.

\subsection{Real-World Experiments}

\begin{figure}[!t]
    \centering
\includegraphics[width=0.95\columnwidth]
    {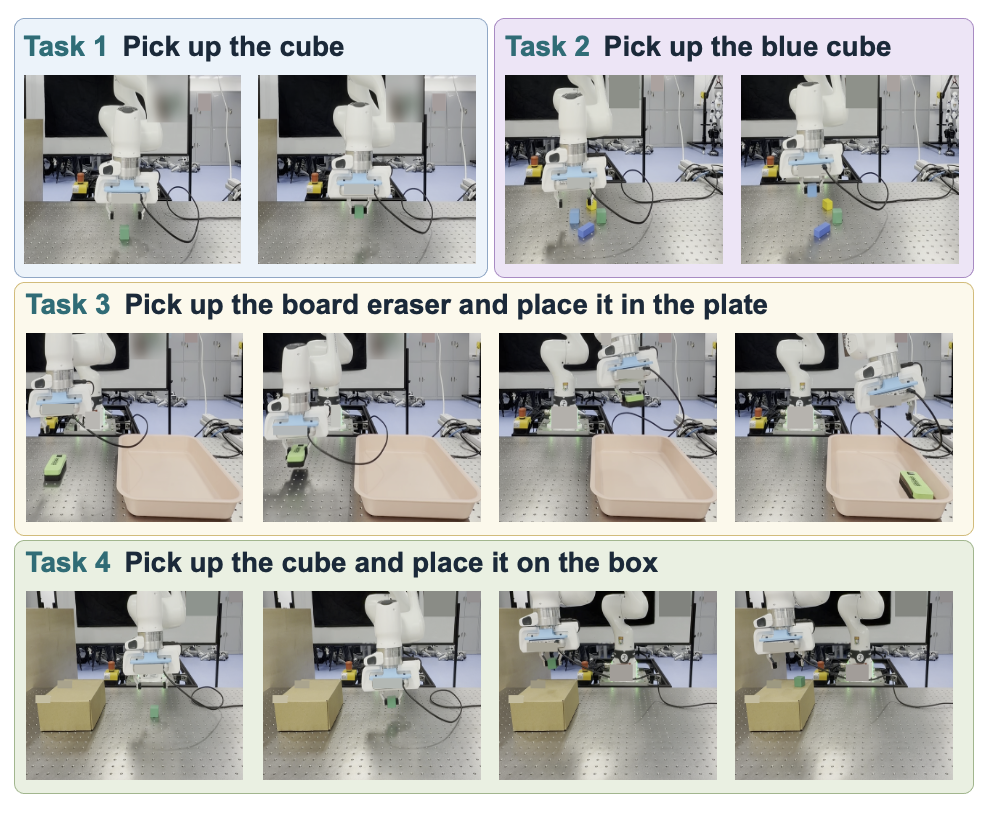}
    \caption{Execution sequences of four real-world manipulation
tasks, progressing from left to right.}
    \label{fig:real_world_tasks}
\end{figure}

We further investigate whether the efficiency gains observed
in simulation translate to physical manipulation on an
embedded computing platform.
Fig.~\ref{fig:real_world_tasks} illustrates the execution
of four real-world tasks involving object grasping and
spatially constrained placement.
As reported in Table~\ref{tab:real_world}, despite removing
75\% of the visual tokens, InfoGainVLA achieves an average
success rate of 81.9\%, compared with 83.8\% for the dense
policy, while matching its performance on Task 2 and
surpassing it on Task 3.
Meanwhile, InfoGainVLA reduces LLM FLOPs by 65.4\% and
E2E latency from 350.48 to 187.84 ms, delivering a
1.87$\times$ inference speedup on NVIDIA Jetson Thor.
These results demonstrate the practical benefits
of effective visual information utilization for accurate
and efficient robotic manipulation under limited
computational resources.

\section{Ablation Study}

\subsection{AGTP Architecture and Multi-View Allocation}

Table~\ref{tab:agtp_ablation} examines the contributions
of AGTP components and adaptive multi-view allocation. The
contributions of spatial and global contextual features
become increasingly pronounced under tighter token
budgets. Removing the spatial branch or global context
reduces the average success rate by 0.6 percentage
points at 75\% pruning, while the corresponding
reductions increase to 1.6 and 1.8 percentage points
at 87.5\% pruning. Removing both components further
increases the performance drop from 1.5 to 2.8
percentage points.

\begin{table}[h]
\centering
\caption{Ablation of AGTP architecture and multi-view
allocation on LIBERO. Parentheses indicate changes
from the full model (pp).}
\label{tab:agtp_ablation}

\footnotesize
\renewcommand{\arraystretch}{1.00}
\setlength{\tabcolsep}{3pt}
\setlength{\aboverulesep}{0.3ex}
\setlength{\belowrulesep}{0.4ex}

\begin{tabular*}{\columnwidth}{
@{\extracolsep{\fill}}ccccc@{}}
\toprule
Pruning & Spatial & Global & Adaptive & Average \\
Ratio & Branch & Context & Allocation & SR (\%) $\uparrow$ \\
\midrule

\multirow{5}{*}{87.5\%}
& \cmark & \cmark & \cmark & \textbf{95.9} \\
& \cmark & \xmark & \cmark & 94.1 ($-1.8$) \\
& \xmark & \cmark & \cmark & 94.3 ($-1.6$) \\
& \xmark & \xmark & \cmark & 93.1 ($-2.8$) \\
& \cmark & \cmark & \xmark & 93.7 ($-2.2$) \\

\midrule

\multirow{5}{*}{75\%}
& \cmark & \cmark & \cmark & \textbf{97.0} \\
& \cmark & \xmark & \cmark & 96.4 ($-0.6$) \\
& \xmark & \cmark & \cmark & 96.4 ($-0.6$) \\
& \xmark & \xmark & \cmark & 95.5 ($-1.5$) \\
& \cmark & \cmark & \xmark & 96.5 ($-0.5$) \\

\bottomrule
\end{tabular*}
\end{table}

However, accurate token prioritization does not necessarily
translate into effective utilization across views when
their budgets are fixed.
Replacing adaptive allocation with fixed per-view
budgets increases the performance drop from 0.5 to
2.2 percentage points as the pruning ratio rises
from 75\% to 87.5\%.
These results, together with the visualization in
Fig.~\ref{fig:token_visualization}, highlight the growing
importance of accurate token utility estimation and
adaptive allocation of complementary visual information
under aggressive pruning.

\subsection{Effectiveness of Attention Gating}

We compare Attention Logit Gating with two feature-level
alternatives on LIBERO-Long10: Multiplicative Gating,
$\tilde{\mathbf{x}}_i=s_i\mathbf{x}_i$, and Black Embedding
Gating, $\tilde{\mathbf{x}}_i=s_i\mathbf{x}_i+
\sqrt{1-s_i^2}\mathbf{x}_{\mathrm{black}}$,
where $s_i$ denotes the SoftTopK weight.
The soft-to-hard action discrepancy (SHAD) is defined as
\begin{equation}
    \mathrm{SHAD} =
    \frac{1}{MHD}
    \sum_{n=1}^{M}
    \left\|
    \hat{\mathbf{a}}_n^{G}-
    \hat{\mathbf{a}}_n^{H}
    \right\|_1,
\end{equation}
$M$, $H$, and $D$ denote the sample count,
action horizon, and action dimension respectively.
Binary SHAD replaces soft weights with binary Top-$K$
weights and remains nonzero under attention gating
due to finite suppression without physical token removal.
As shown in Table~\ref{tab:gating_ablation},
the discrepancy between gating and hard pruning becomes
more consequential as the token budget decreases.
Multiplicative Gating exhibits substantial performance
degradation, whereas Attention Logit Gating maintains
a success rate of 90.4\% at 87.5\% pruning.
Compared with Black Embedding Gating, the lower SHAD
(0.038 vs.~0.047) is accompanied by a 3.6-percentage-point
improvement in success rate, showing that closer
soft-to-hard alignment allows the learned token selection
strategy to be more effectively realized during inference.
\begin{table}[H]
\centering
\caption{Ablation of gating mechanisms on
LIBERO-Long10 under different pruning ratios.}
\label{tab:gating_ablation}

\footnotesize
\renewcommand{\arraystretch}{1.00}
\setlength{\tabcolsep}{3pt}
\setlength{\aboverulesep}{0.3ex}
\setlength{\belowrulesep}{0.4ex}

\begin{tabular*}{\columnwidth}{
@{\extracolsep{\fill}}
c c c c c
@{}
}

\toprule

\parbox[c][3.1\baselineskip][c]{0.2\columnwidth}{
    \centering Pruning Ratio
} &

\parbox[c][3.1\baselineskip][c]{0.24\columnwidth}{
    \centering Gating Method
} &

\parbox[c][3.1\baselineskip][c]{0.12\columnwidth}{
    \centering SHAD $\downarrow$
} &

\parbox[c][3.1\baselineskip][c]{0.22\columnwidth}{
    \centering Binary SHAD $\downarrow$
} &

\parbox[c][3.1\baselineskip][c]{0.08\columnwidth}{
    \centering SR $\uparrow$
} \\

\midrule

\multirow{3}{*}{75\%}
& Multiplicative
& 0.293 & 0.269 & 81.3 \\

& Black Embedding
& 0.033 & 0.033 & 92.4 \\

& \textbf{Attention Logit}
& \textbf{0.031}
& \textbf{0.029}
& \textbf{93.7} \\

\midrule

\multirow{3}{*}{87.5\%}
& Multiplicative
& 0.441 & 0.364 & 32.1 \\

& Black Embedding
& 0.047 & 0.046 & 86.8 \\

& \textbf{Attention Logit}
& \textbf{0.038}
& \textbf{0.036}
& \textbf{90.4} \\

\bottomrule

\end{tabular*}
\end{table}

\subsection{GT-Priority Optimization}

\begin{figure}[H]
    \centering

    \includegraphics[width=0.4\textwidth]{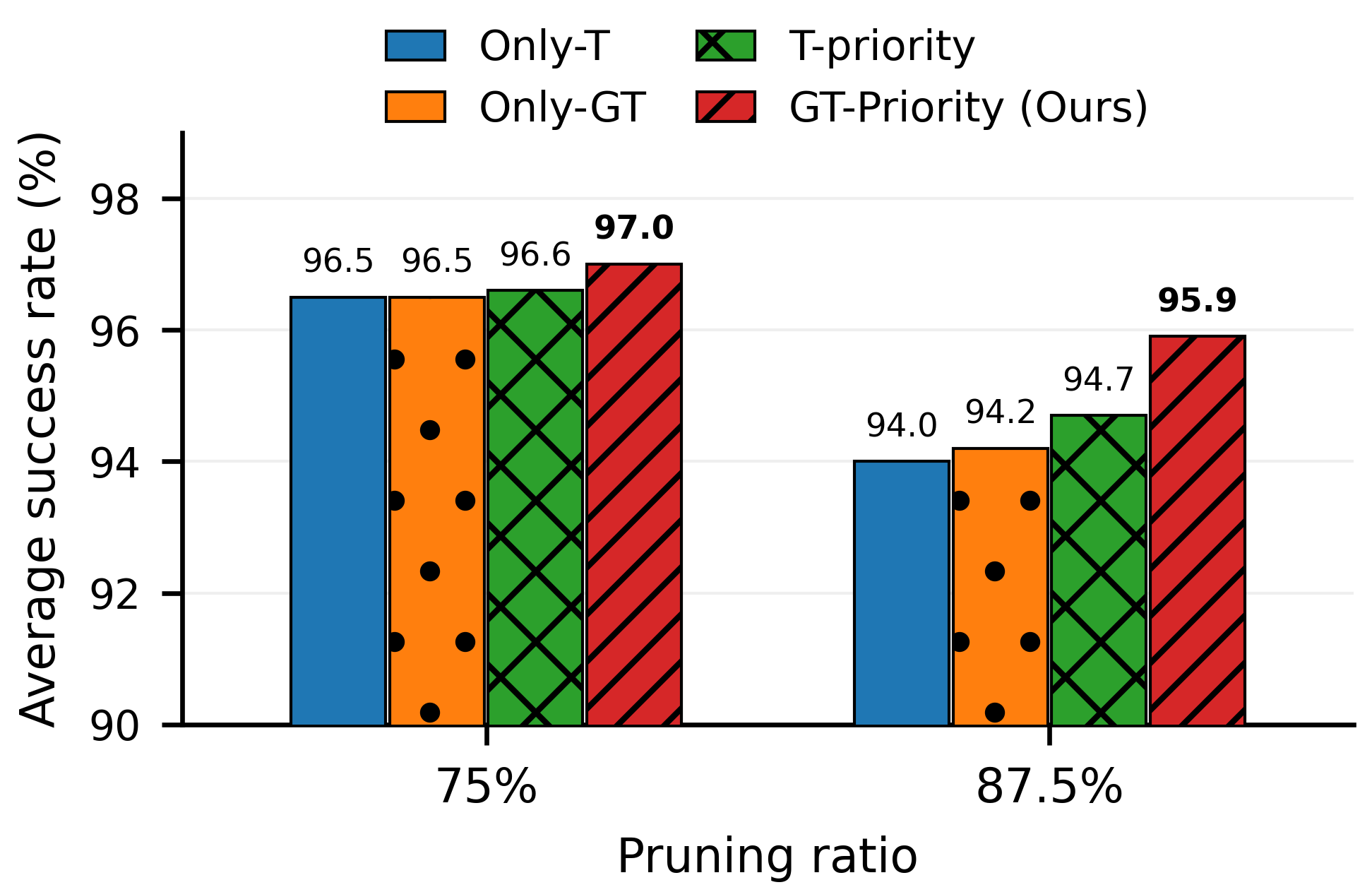}
    \caption{Ablation study of different gradient
    optimization strategies on LIBERO using OpenVLA-OFT.
    Average success rates are compared at pruning
    ratios of 75\% and 87.5\%.}
    \label{fig:gt_priority_ablation}
\end{figure}

Selecting visual tokens solely to reproduce
dense-model predictions limits the optimization
target to teacher imitation, whereas ground-truth
supervision directly guides token selection toward
accurate action prediction.
As shown in Fig.~\ref{fig:gt_priority_ablation},
GT-Priority outperforms both Only-T and Only-GT,
reflecting the complementary roles of ground-truth
supervision and dense teacher guidance.
The comparison with T-Priority further reveals
the importance of optimization priority, as both
strategies exploit the same supervision signals.
By removing conflicting teacher-gradient components
and constraining the auxiliary contribution,
GT-Priority directs token selection toward
ground-truth actions without discarding the
knowledge provided by the dense teacher.
Its advantage over T-Priority increases from 0.4
to 1.2 percentage points as the pruning ratio
rises from 75\% to 87.5\%, making the choice of
optimization priority particularly important under
limited token budgets.

\section{Conclusion}

We present InfoGainVLA, an action guided multi-view
sparsification framework \rev{that aims to maximize
information gain for action prediction under a shared
visual token budget. Through adaptive multi-view allocation,
differentiable attention gating and GT-priority optimization,
InfoGainVLA effectively learns and exploits visual token
utility under aggressive pruning.}
On LIBERO, it maintains a 95.9\% average success rate
at 87.5\% pruning with a 1.89$\times$ inference speedup.
\rev{The benefits of these designs become increasingly
pronounced as the visual token budget decreases,
highlighting the importance of effective information
utilization.} Cross-architecture and real-world experiments
further validate its applicability to efficient robotic
deployment.

\bibliographystyle{IEEEtran}
\bibliography{references}

@InProceedings{kim2025openvla,
  title = 	 {{OpenVLA}: An Open-Source Vision-Language-Action Model},
  author={Kim, Moo Jin and others},
  booktitle = 	 {Proceedings of The 8th Conference on Robot Learning},
  pages = 	 {2679--2713},
  year = 	 {2025},
  editor = 	 {Agrawal, Pulkit and Kroemer, Oliver and Burgard, Wolfram},
  volume = 	 {270},
  series = 	 {Proceedings of Machine Learning Research},
  month = 	 {06--09 Nov},
  publisher =    {PMLR},
  url = 	 {https://proceedings.mlr.press/v270/kim25c.html}
}

@misc{black2025pi0,
      title={$\pi_0$: A Vision-Language-Action Flow Model for General Robot Control}, 
      author={Black, Kevin and others},
      year={2026},
      eprint={2410.24164},
      archivePrefix={arXiv},
      primaryClass={cs.LG},
      url={https://arxiv.org/abs/2410.24164}, 
}

@misc{wang2026specprune,
      title={SpecPrune-VLA: Accelerating Vision-Language-Action Models via Action-Aware Self-Speculative Pruning}, 
      author={Wang, Hanzhen and others},
      year={2026},
      eprint={2509.05614},
      archivePrefix={arXiv},
      primaryClass={cs.CV},
      url={https://arxiv.org/abs/2509.05614}, 
}

@misc{chen2024image,
      title={An Image is Worth 1/2 Tokens After Layer 2: Plug-and-Play Inference Acceleration for Large Vision-Language Models}, 
      author={Chen, Liang and others},
      year={2024},
      eprint={2403.06764},
      archivePrefix={arXiv},
      primaryClass={cs.CV},
      url={https://arxiv.org/abs/2403.06764}, 
}

@misc{zhang2025sparsevlm,
      title={{SparseVLM}: Visual Token Sparsification for Efficient Vision-Language Model Inference}, 
      author={Zhang, Yuan and others},
      year={2025},
      eprint={2410.04417},
      archivePrefix={arXiv},
      primaryClass={cs.CV},
      url={https://arxiv.org/abs/2410.04417}, 
}

@misc{liu2025vlapruner,
      title={Bridging the Semantic-Action Gap in Visual Token Pruning for Efficient VLA Inference}, 
      author={Liu, Ziyan and others},
      year={2026},
      eprint={2511.16449},
      archivePrefix={arXiv},
      primaryClass={cs.CV},
      url={https://arxiv.org/abs/2511.16449}, 
}

@misc{du2026vlaacl,
      title = {{VLA-ACL}: Action-Consistent Visual Token Pruning for Efficient Vision-Language-Action Models},
      author={Du, Owen and others},
      year={2026},
      eprint={2610.08133},
      archivePrefix={arXiv},
      primaryClass={cs.RO},
      url={https://arxiv.org/abs/2610.08133}, 
}

@misc{li2026bfaplusplus,
      title={BFA++: Hierarchical Best-Feature-Aware Token Prune for Multi-View Vision Language Action Model}, 
      author={Li, Haosheng and others},
      year={2026},
      eprint={2602.20566},
      archivePrefix={arXiv},
      primaryClass={cs.RO},
      url={https://arxiv.org/abs/2602.20566}, 
}

@misc{xiong2026prune2drive,
      title={Prune2Drive: A Plug-and-Play Framework for Accelerating Vision-Language Models in Autonomous Driving}, 
      author={Xiong, Minhao and others},
      year={2026},
      eprint={2508.13305},
      archivePrefix={arXiv},
      primaryClass={cs.CV},
      url={https://arxiv.org/abs/2508.13305}, 
}

@misc{he2026diffprune,
      title={DiffPrune: differentiable information throttling for token pruning in vision-language models}, 
      author={Landi He and Mingde Yao and Shawn Young and Lijian Xu},
      year={2026},
      eprint={2608.01985},
      archivePrefix={arXiv},
      primaryClass={cs.CV},
      url={https://arxiv.org/abs/2608.01985}, 
}

@misc{zitkovich2023rt2,
      title={{RT-2}: Vision-Language-Action Models Transfer Web Knowledge to Robotic Control}, 
      author={Zitkovich, Brianna and others},
      year={2023},
      eprint={2307.15818},
      archivePrefix={arXiv},
      primaryClass={cs.RO},
      url={https://arxiv.org/abs/2307.15818}, 
}

@misc{kim2025oft,
      title={Fine-Tuning Vision-Language-Action Models: Optimizing Speed and Success}, 
      author={Moo Jin Kim and Chelsea Finn and Percy Liang},
      year={2025},
      eprint={2502.19645},
      archivePrefix={arXiv},
      primaryClass={cs.RO},
      url={https://arxiv.org/abs/2502.19645}, 
}

@misc{black2025pi05,
      title={$\pi_{0.5}$: a Vision-Language-Action Model with Open-World Generalization}, 
      author={Black, Kevin and others},
      year={2025},
      eprint={2504.16054},
      archivePrefix={arXiv},
      primaryClass={cs.LG},
      url={https://arxiv.org/abs/2504.16054}, 
}

@misc{xu2025vlacache,
      title={VLA-Cache: Efficient Vision-Language-Action Manipulation via Adaptive Token Caching}, 
      author={Siyu Xu and Yunke Wang and Chenghao Xia and Dihao Zhu and Tao Huang and Chang Xu},
      year={2025},
      eprint={2502.02175},
      archivePrefix={arXiv},
      primaryClass={cs.RO},
      url={https://arxiv.org/abs/2502.02175}, 
}

@misc{xu2026fastvla,
      title={FastVLA: Task-Conditioned and Temporally Adaptive Visual Token Compression for Efficient Vision-Language-Action Models}, 
      author={Jiuyi Xu and Chengyuan Qian and Zhengzhong Tu and Yang Sui and Yangming Shi},
      year={2026},
      eprint={2610.22146},
      archivePrefix={arXiv},
      primaryClass={cs.RO},
      url={https://arxiv.org/abs/2610.22146}, 
}

@misc{yang2025efficientvla,
      title={EfficientVLA: Training-Free Acceleration and Compression for Vision-Language-Action Models}, 
      author={Yang, Yantai and others},
      year={2025},
      eprint={2506.10100},
      archivePrefix={arXiv},
      primaryClass={cs.CV},
      url={https://arxiv.org/abs/2506.10100}, 
}

@misc{jiang2025lightvla,
      title={The Better You Learn, The Smarter You Prune: Towards Efficient Vision-language-action Models via Differentiable Token Pruning}, 
      author={Jiang, Titong and others},
      year={2025},
      eprint={2509.12594},
      archivePrefix={arXiv},
      primaryClass={cs.RO},
      url={https://arxiv.org/abs/2509.12594}, 
}

@misc{brohan2023rt1,
      title={RT-1: Robotics Transformer for Real-World Control at Scale}, 
      author={Brohan, Anthony and others},
      year={2023},
      eprint={2212.06817},
      archivePrefix={arXiv},
      primaryClass={cs.RO},
      url={https://arxiv.org/abs/2212.06817}, 
}

@misc{ghosh2024octo,
      title={Octo: An Open-Source Generalist Robot Policy}, 
      author={Ghosh, Dibya and others},
      booktitle = {Proceedings of Robotics: Science and Systems},
      year={2024},
      eprint={2405.12213},
      archivePrefix={arXiv},
      primaryClass={cs.RO},
      url={https://arxiv.org/abs/2405.12213}, 
}

@conference{yang2025visionzip,
  author = {Yang, Senqiao and others},
  title = {VisionZip: Longer is Better but Not Necessary in Vision Language Models},
  booktitle = {Proceedings of the IEEE/CVF Conference on Computer Vision and Pattern Recognition},
  year = {2025},
  pages = {19792--19802},
}

@misc{xing2025pyramiddrop,
      title={PyramidDrop: Accelerating Your Large Vision-Language Models via Pyramid Visual Redundancy Reduction}, 
      author={Xing, Long and others},
      year={2025},
      eprint={2410.17247},
      archivePrefix={arXiv},
      primaryClass={cs.CV},
      url={https://arxiv.org/abs/2410.17247}, 
}

@misc{zhang2025vispruner,
      title={Beyond Text-Visual Attention: Exploiting Visual Cues for Effective Token Pruning in VLMs}, 
      author={Zhang, Qizhe and others},
      year={2025},
      eprint={2412.01818},
      archivePrefix={arXiv},
      primaryClass={cs.CV},
      url={https://arxiv.org/abs/2412.01818}, 
}

@misc{rao2021dynamicvit,
      title={DynamicViT: Efficient Vision Transformers with Dynamic Token Sparsification}, 
      author={Yongming Rao and Wenliang Zhao and Benlin Liu and Jiwen Lu and Jie Zhou and Cho-Jui Hsieh},
      year={2021},
      eprint={2106.02034},
      archivePrefix={arXiv},
      primaryClass={cs.CV},
      url={https://arxiv.org/abs/2106.02034}, 
}

@inproceedings{yin2022avit,
        title={{A}-{V}i{T}: {A}daptive Tokens for Efficient Vision Transformer},
        author={Yin, Hongxu and Vahdat, Arash and Alvarez, Jose and Mallya, Arun and Kautz, Jan and Molchanov, Pavlo},
        booktitle={Proceedings of the IEEE/CVF Conference on Computer Vision and Pattern Recognition},
        year={2022}
    }

@misc{liu2023libero,
      title={LIBERO: Benchmarking Knowledge Transfer for Lifelong Robot Learning}, 
      author={Liu, Bo and others},
      year={2023},
      eprint={2306.03310},
      archivePrefix={arXiv},
      primaryClass={cs.AI},
      url={https://arxiv.org/abs/2306.03310}, 
}

@article{ye2026starvlaalpha,
  author = {Ye, Jinhui and others},
  title = {{StarVLA}-$\alpha$: Reducing Complexity in Vision-Language-Action Systems},
  journal = {arXiv preprint arXiv:2604.11757},
  year = {2026},
  eprint = {2604.11757},
  archiveprefix = {arXiv},
  primaryclass = {cs.RO},
  url = {https://arxiv.org/abs/2604.11757},
}

@misc{alvar2025divprunediversitybasedvisualtoken,
      title={DivPrune: Diversity-based Visual Token Pruning for Large Multimodal Models}, 
      author={Saeed Ranjbar Alvar and Gursimran Singh and Mohammad Akbari and Yong Zhang},
      year={2025},
      eprint={2503.02175},
      archivePrefix={arXiv},
      primaryClass={cs.CV},
      url={https://arxiv.org/abs/2503.02175}, 
}

@misc{xing2026apsvla,
      title={APS-VLA: Action-Guided and Future-Aware Token Pruning for Efficient Vision-Language-Action Models}, 
      author={Xiaoyang Xing and Chun-Mei Feng and Anthony Cohn and Xiaoliang Gong and Asoke Nandi},
      year={2026},
      eprint={2611.13030},
      archivePrefix={arXiv},
      primaryClass={cs.AI},
      url={https://arxiv.org/abs/2611.13030}, 
}

@misc{moon2026actprune,
      title={ActPrune: Action-Grounded Visual Token Pruning for Efficient Vision-Language-Action Models}, 
      author={Sungwon Moon and Minji Kim and Hyemin Boo and Daeun Song and Jiyoung Lee},
      year={2026},
      eprint={2611.08827},
      archivePrefix={arXiv},
      primaryClass={cs.RO},
      url={https://arxiv.org/abs/2611.08827}, 
}

@misc{yu2020gradient,
      title={Gradient Surgery for Multi-Task Learning}, 
      author={Tianhe Yu and Saurabh Kumar and Abhishek Gupta and Sergey Levine and Karol Hausman and Chelsea Finn},
      booktitle={Advances in Neural Information
             Processing Systems},
      year={2020},
      eprint={2001.06782},
      archivePrefix={arXiv},
      primaryClass={cs.LG},
      url={https://arxiv.org/abs/2001.06782}, 
}

\clearpage
\appendices

\section{Training and Inference of InfoGainVLA}
\label{app:algorithm}

Algorithm~\ref{alg:infogainvla} summarizes the training
and inference procedures of InfoGainVLA.
During training, AGTP learns action related token
importance through global soft selection, differentiable
attention gating, and GT-priority optimization.
During inference, the learned token priorities are
converted into physical token selection through
global Top-$K$.

\begin{algorithm}[H]
\caption{Training and Inference of InfoGainVLA}
\label{alg:infogainvla}
\small
\begin{algorithmic}[1]

\REQUIRE Demonstration dataset $\mathcal D$,
frozen visual encoder $E_\theta$,
frozen VLA predictor $F_\theta$,
global budget $K$, training steps $T$,
gradient accumulation steps $M$.

\ENSURE Trained AGTP $f_\phi$ and sparse VLA inference.

\STATE \textbf{Training}
\STATE Initialize AGTP parameters $\phi$ and AdamW

\FOR{$s=1,\ldots,T$}

    \STATE $\alpha_s,\eta_s \leftarrow
    \operatorname{Schedule}(s)$

    \STATE $\mathbf g,\mathbf t\leftarrow\mathbf 0,\mathbf 0$

    \FOR{$m=1,\ldots,M$}

        \STATE Sample $(O,C,\mathbf a^{GT})\sim\mathcal D$

        \STATE $\mathbf X\leftarrow E_\theta(O)$

        \STATE $\hat{\mathbf a}^{D}\leftarrow
        \operatorname{sg}[F_\theta(\mathbf X,C;\mathbf 0)]$

        \STATE $\mathbf h\leftarrow f_\phi(\mathbf X)$

        \STATE $\mathbf z\leftarrow
        \operatorname{SoftTopK}(\mathbf h,K,\alpha_s)$

        \STATE $\mathbf b\leftarrow\mathbf 0$

        \STATE $b_j\leftarrow\log(z_j+\epsilon),
        \quad j\in\mathcal V$

        \STATE $\hat{\mathbf a}^{G}\leftarrow
        F_\theta(\mathbf X,C;\mathbf b)$

        \STATE $\mathcal L_{GT}\leftarrow
        \ell_1(\hat{\mathbf a}^{G},\mathbf a^{GT})$

        \STATE $\mathcal L_T\leftarrow
        \ell_1(\hat{\mathbf a}^{G},\hat{\mathbf a}^{D})$

        \STATE $\mathbf g\leftarrow
        \mathbf g+\frac{1}{M}\nabla_\phi\mathcal L_{GT}$

        \STATE $\mathbf t\leftarrow
        \mathbf t+\frac{1}{M}\nabla_\phi\mathcal L_T$

    \ENDFOR

    \STATE $\tilde{\mathbf t}\leftarrow\mathbf t$

    \IF{$\mathbf g^\top\mathbf t<0$
    and $\|\mathbf g\|_2^2>\epsilon_g$}

        \STATE $\displaystyle
        \tilde{\mathbf t}\leftarrow
        \mathbf t-
        \frac{\mathbf g^\top\mathbf t}
        {\|\mathbf g\|_2^2}\mathbf g$

    \ENDIF

    \STATE $\beta_{\mathrm{eff}}\leftarrow 0$

    \IF{$\|\mathbf g\|_2^2>\epsilon_g$
    and $\beta\|\tilde{\mathbf t}\|_2>\epsilon_g$}

        \STATE $\displaystyle
        \beta_{\mathrm{eff}}\leftarrow
        \min\left(
        \beta,
        \frac{c\|\mathbf g\|_2}
        {\|\tilde{\mathbf t}\|_2}
        \right)$

    \ENDIF

    \STATE $\mathbf g_{\mathrm{final}}\leftarrow
    \mathbf g+\beta_{\mathrm{eff}}\tilde{\mathbf t}$

    \STATE $\mathbf g_{\mathrm{final}}\leftarrow
    \operatorname{ClipNorm}(\mathbf g_{\mathrm{final}},1.0)$

    \STATE $\phi\leftarrow
    \operatorname{AdamWStep}
    (\phi,\mathbf g_{\mathrm{final}},\eta_s)$

\ENDFOR

\STATE \textbf{Inference for observation $(O,C)$}

\STATE $\mathbf X\leftarrow E_\theta(O)$

\STATE $\mathbf h\leftarrow f_\phi(\mathbf X)$

\STATE $\mathcal I_K\leftarrow
\operatorname{TopK}(\mathbf h,K)$

\STATE $K_v\leftarrow|\mathcal I_K\cap\mathcal V_v|,
\quad \sum_{v=1}^{V}K_v=K$

\STATE $\mathcal I_K\leftarrow
\operatorname{Sort}(\mathcal I_K)$

\STATE $\hat{\mathbf a}\leftarrow
F_\theta(\mathbf X_{\mathcal I_K},C;\mathbf 0)$

\RETURN $\hat{\mathbf a}$

\end{algorithmic}
\end{algorithm}

Here, $O$ denotes multi-view observations, $C$ denotes
nonvisual conditioning inputs, and $\mathcal V$ denotes
the prunable visual token indices.
The operator $\operatorname{sg}$ stops gradient
propagation through the dense teacher.
The attention bias $\mathbf b$ is added to visual key
logits in all LLM attention layers while preserving the
original attention masks.
We use $\beta=0.3$, $c=0.5$, $\epsilon=10^{-6}$,
and $\epsilon_g=10^{-12}$.
For flow matching based VLA models, action regression
targets are replaced by velocity prediction targets
under shared noise and flow time.

\section{Hardware-Aware Token Budget Selection}
\label{app:hardware_aware}

\subsection{{Hardware Latency and Marginal Computational Cost}}

To characterize the hardware-dependent latency profile,
we measure the inference latency of OpenVLA-OFT on
an NVIDIA RTX 5090 GPU across different total LLM
sequence lengths. The mean latency and percentile
interval at each sequence length $S$ are computed as

\begin{equation}
\begin{aligned}
\overline{T}_m(S)
&= \frac{1}{M_S}\sum_{j=1}^{M_S}t_{m,j}(S),\\
\mathcal{I}_m(S)
&=[Q_{0.1}(t_m(S)),Q_{0.9}(t_m(S))],
\end{aligned}
\end{equation}
$m\in\{\mathrm{E2E},\mathrm{LLM}\}$, $M_S$
denotes the number of measurements at sequence length
$S$, and $Q_{0.1}$ and $Q_{0.9}$ denote the 10th and
90th percentiles, respectively.

To quantify the additional hardware cost of retaining
one more visual token, we define the marginal latency
cost as
\begin{equation}
\Delta T_m(S)
=
\overline{T}_m(S+1)-\overline{T}_m(S).
\label{eq:marginal_latency}
\end{equation}

\begin{figure*}[!t]
    \centering
    \includegraphics[width=0.85\textwidth]
    {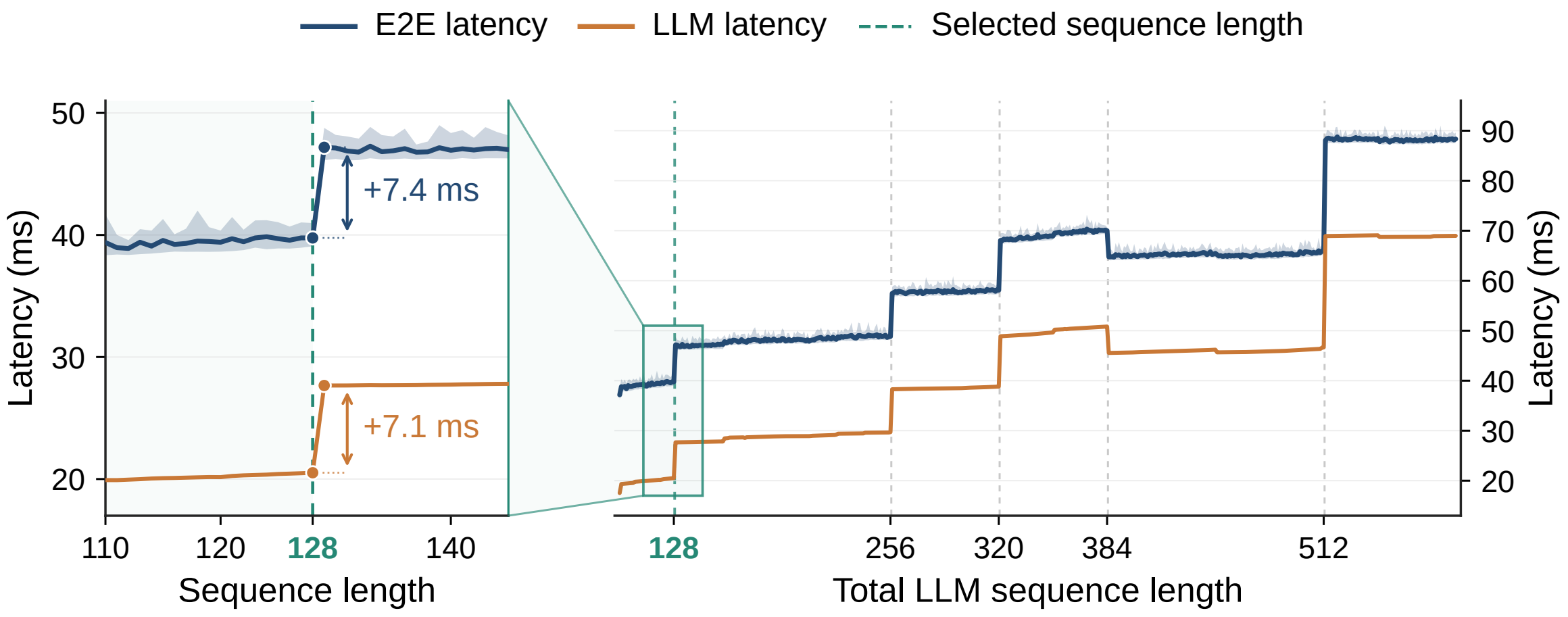}
    \caption{Inference latency versus total LLM sequence
    length on RTX 5090.
    The inset highlights the latency jump from 128 to
    129 tokens.
    Shaded regions indicate the 10th to 90th percentile
    ranges.}
    \label{fig:hardware_latency}
\end{figure*}

As shown in Fig.~\ref{fig:hardware_latency}, the marginal
latency cost varies substantially across sequence lengths.
Increasing the sequence length from 128 to 129 introduces
a 7.4 ms increase in end-to-end latency, of which 7.1 ms
comes from LLM forward computation:
\begin{equation}
\begin{aligned}
\Delta T_{\mathrm{E2E}}(128)&=7.4~\mathrm{ms},\\
\Delta T_{\mathrm{LLM}}(128)&=7.1~\mathrm{ms}.
\end{aligned}
\end{equation}

In contrast, retaining additional tokens within the same
latency plateau incurs little additional latency.
We characterize the available sequence capacity under
a latency tolerance $\delta$ as
\begin{equation}
\begin{aligned}
S_{\max}(S,\delta)
&=\max_{s\in\mathcal{S},\,s\geq S} s,\\
\mathrm{s.t.}\quad
&\max_{\substack{u\in\mathcal{S}\\S\leq u\leq s}}
\overline{T}_{\mathrm{E2E}}(u)\\
&\leq
\overline{T}_{\mathrm{E2E}}(S)+\delta.
\end{aligned}
\label{eq:sequence_capacity}
\end{equation}
$\mathcal{S}$ denotes the measured sequence
lengths.The remaining sequence capacity is therefore
\begin{equation}
C_{\mathrm{free}}(S,\delta)
=
S_{\max}(S,\delta)-S.
\label{eq:remaining_capacity}
\end{equation}

The measured latency profile reveals that reducing
visual tokens does not necessarily reduce inference
latency. Conversely, additional action relevant visual
information can be retained within the available
sequence capacity at negligible marginal latency cost.
This motivates jointly considering information gain
and hardware cost when determining the global visual
token budget.

\subsection{{Information Gain Guided Token Budget Selection}}

We extend this insight to VLA inference by considering
both the action related information provided by visual
tokens and their marginal hardware cost. Rather than
simply minimizing the visual token count, our objective
is to maximize task benefits under actual inference
latency constraints.

\textbf{Action Relevant Information Gain.}
Let $A^{*}$ denote the ground-truth action, $Z_K$ the
retained visual tokens, and $C$ the nonvisual
conditioning information. The action relevant
information gain of the retained tokens is defined as
\begin{equation}
\begin{aligned}
\mathcal{G}(K)
&= I(A^{*};Z_K\mid C)\\
&= H(A^{*}\mid C)
-H(A^{*}\mid Z_K,C).
\end{aligned}
\label{eq:action_information_gain}
\end{equation}

Under a fixed token ranking, the marginal information
gain of retaining an additional visual token $x_j$ is
\begin{equation}
\Delta\mathcal{G}_j
=
I(A^{*};x_j\mid Z_K,C).
\label{eq:marginal_information_gain}
\end{equation}

This formulation characterizes the additional
action related information contributed by a token
beyond the information already retained across
camera views. Rather than explicitly estimating
conditional mutual information, InfoGainVLA learns
token importance through action level supervision
to prioritize visual information useful for
action prediction.

\textbf{Information Gain versus Hardware Cost.}
From an information-theoretic perspective, the
potential utility of retaining visual tokens can
be formulated as
\begin{equation}
\mathcal{U}_{I}(K,S)
=
\mathcal{G}(K)
-
\lambda_I\overline{T}_{\mathrm{E2E}}(S),
\label{eq:information_latency_objective}
\end{equation}
where $\lambda_I\geq0$ controls the relative cost
of inference latency.

For a fixed token ranking and unchanged nonvisual
inputs, the marginal utility of retaining one
additional visual token is
\begin{equation}
\Delta\mathcal{U}_{I,j}
=
\Delta\mathcal{G}_j
-
\lambda_I\Delta T_{\mathrm{E2E}}(S).
\label{eq:marginal_token_utility}
\end{equation}

As revealed by the measured latency profile,
the marginal latency cost varies substantially
across sequence lengths. Within a latency plateau,
$\Delta T_{\mathrm{E2E}}(S)\approx0$, and thus
\begin{equation}
\Delta\mathcal{U}_{I,j}
\approx
\Delta\mathcal{G}_j.
\end{equation}

This indicates that the available sequence
capacity can potentially be exploited to retain
additional action related information without
a proportional increase in inference latency.
We therefore select candidate sequence lengths
near the upper boundaries of measured latency
plateaus, utilizing the available capacity
defined in Eq.~\eqref{eq:sequence_capacity}.

The visual token budget for input $i$ is determined by
\begin{equation}
\begin{aligned}
K_i(S^\star)
&= S^\star-N_{\mathrm{nonvisual},i},\\
S_i
&= N_{\mathrm{nonvisual},i}+K_i(S^\star)
= S^\star.
\end{aligned}
\label{eq:hardware_budget}
\end{equation}
$N_{\mathrm{nonvisual},i}$ denotes the number of
nonvisual tokens. The resulting budget $K_i$ is
allocated across camera views using the global
Top-$K_i$ selection defined in
Eq.~\eqref{eq:global_topk}.

\textbf{Task Benefit Maximization.}
While information gain characterizes the potential
value of additional visual tokens, the practical
objective of robotic deployment is to maximize
task performance relative to inference latency.

Let $q$ denote a candidate budget configuration,
with $R(q)=\mathrm{SR}(q)$ expressed as a percentage
and $T(q)$ denoting its mean end-to-end inference
latency in milliseconds.
Relative to a reference configuration $q_0$,
the task benefit and additional latency cost
are defined as
\begin{equation}
\begin{aligned}
\Delta R(q;q_0)
&= R(q)-R(q_0),\\
\Delta T(q;q_0)
&= T(q)-T(q_0).
\end{aligned}
\label{eq:task_benefit_latency}
\end{equation}

The budget selection objective can therefore
be formulated from a net benefit perspective:
\begin{equation}
\begin{aligned}
\mathcal{U}_{R}(q;q_0)
&= \Delta R(q;q_0)
-\lambda_R\Delta T(q;q_0),\\
q^\star
&= \arg\max_{q\in\mathcal{Q}}
\mathcal{U}_{R}(q;q_0),
\end{aligned}
\label{eq:benefit_maximization}
\end{equation}
$\mathcal{Q}$ denotes the candidate budget
configurations and $\lambda_R\geq0$ represents
the relative latency cost in percentage points
per millisecond.

Within a latency plateau, the additional
latency cost is negligible, yielding
\begin{equation}
\mathcal{U}_{R}(q;q_0)
\approx
\Delta R(q;q_0).
\end{equation}

Consequently, improvements in task performance
can be obtained at little additional latency cost.
In contrast, crossing a latency boundary yields
a positive net benefit only when
\begin{equation}
\Delta R(q;q_0)
>
\lambda_R\Delta T(q;q_0).
\end{equation}

For robotic systems with a prescribed mean
inference latency budget $T_{\max}$, the objective
can alternatively be formulated as
\begin{equation}
\begin{aligned}
q^\star
&= \arg\max_{q\in\mathcal{Q}}R(q),\\
\mathrm{s.t.}\quad
& T(q)\leq T_{\max}.
\end{aligned}
\label{eq:latency_constrained_benefit}
\end{equation}

These formulations provide a practical perspective
for evaluating hardware-aware budget selection.
Instead of minimizing token count, we aim to
exploit the available sequence capacity to maximize
task benefits at a given latency operating point.

Following the measured latency profile, we select
two target sequence lengths,
$S^\star\in\{128,256\}$, corresponding to distinct
latency operating regions. For each target sequence
length, AGTP is trained separately for each LIBERO
suite using OpenVLA-OFT. The remaining training and
token selection mechanisms follow the original
InfoGainVLA framework.

\subsection{Performance and Efficiency}

\label{sec:hardware_experiments}

\begin{figure}[!t]
    \centering
    \includegraphics[width=0.95\columnwidth]
    {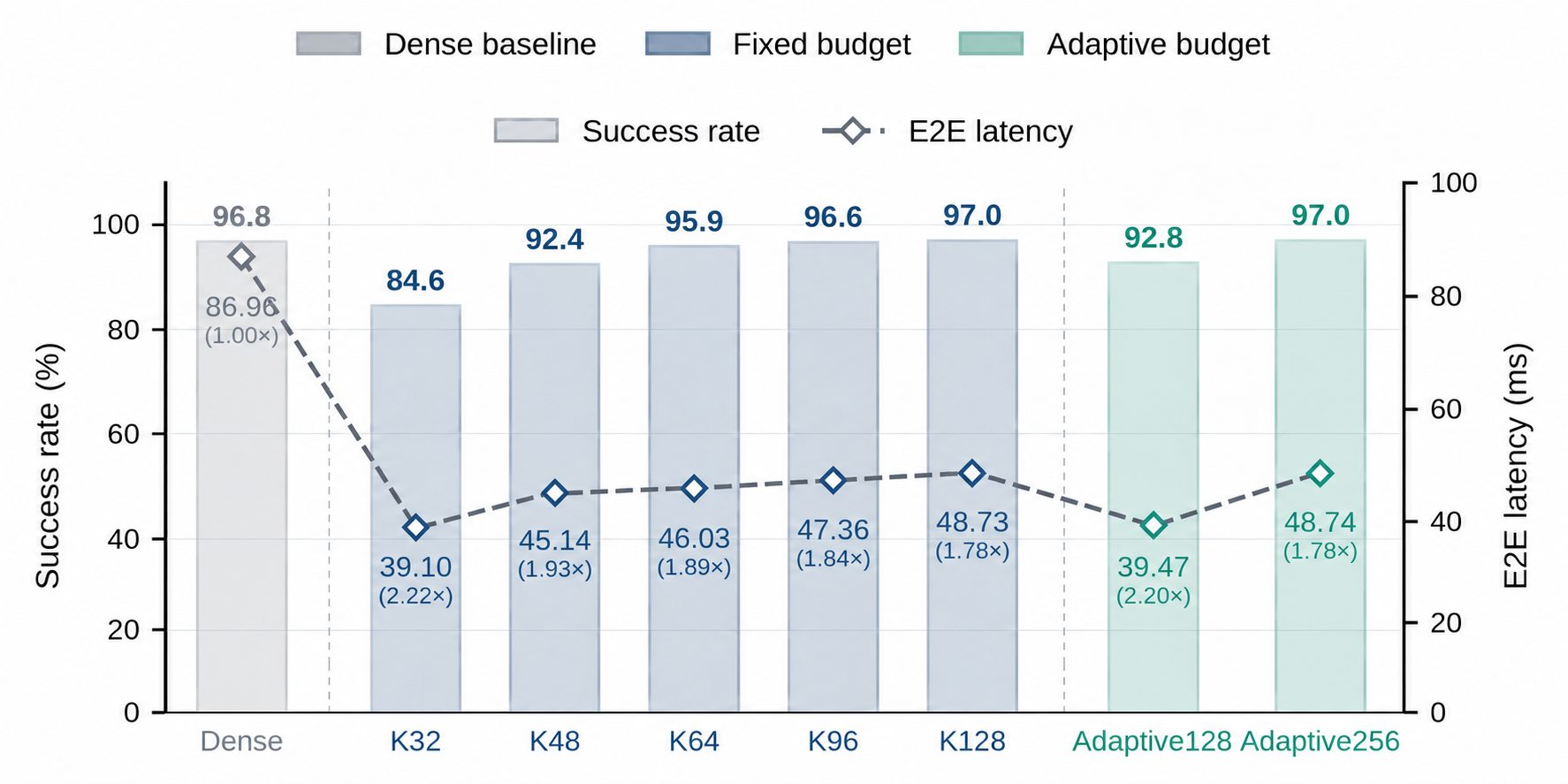}
    \caption{Success rate and E2E latency under fixed
    and adaptive visual token budgets on LIBERO.
    Adaptive128 and Adaptive256 target total sequence
    lengths of 128 and 256.
    Success rates are averaged over three seeds.}
    \label{fig:hardware_performance}
\end{figure}

As shown in Fig.~\ref{fig:hardware_performance},
Adaptive128 achieves a 92.8\% average success rate
with an end-to-end latency of 39.47 ms. Compared
with the fixed budget of 32 visual tokens, it improves
the success rate by approximately 8.2 percentage points
with only 0.37 ms additional latency.

Following the task benefit formulation in
Eq.~\eqref{eq:benefit_maximization}, the net benefit
of Adaptive128 relative to Fixed K32 is
\begin{equation}
\mathcal{U}_{R}
=
8.2-0.37\lambda_R.
\end{equation}

The corresponding task benefit per unit of
additional latency is
\begin{equation}
\eta_R
=
\frac{\Delta R}{\Delta T}
=
\frac{8.2}{0.37}
\approx22.16~\mathrm{pp/ms}.
\end{equation}

This demonstrates that exploiting available sequence
capacity within a latency plateau can substantially
improve task performance at little additional
latency cost.

Furthermore, Adaptive128 achieves a comparable
success rate to Fixed K48 while reducing inference
latency from 45.14 ms to 39.47 ms.

The corresponding net benefit is
\begin{equation}
\mathcal{U}_{R}
=
0.4+5.67\lambda_R>0,
\quad \forall\lambda_R\geq0.
\end{equation}

Adaptive128 therefore Pareto dominates Fixed K48
in terms of the measured average success rate
and inference latency.

Adaptive256 achieves a 97.0\% average success rate
at 48.74 ms while retaining an average of 169.48
visual tokens.

Compared with Adaptive128, moving to the higher
latency operating point yields
\begin{equation}
\mathcal{U}_{R}
=
4.2-9.27\lambda_R,
\end{equation}
with a marginal task benefit of
\begin{equation}
\eta_R
=
\frac{4.2}{9.27}
\approx0.45~\mathrm{pp/ms}.
\end{equation}

The substantially different marginal task benefits
across budget configurations reveal that retaining
additional visual tokens does not yield uniform
returns relative to inference latency.

These results highlight the practical value of
hardware-aware budget selection: exploiting available
sequence capacity within a latency plateau can improve
task performance at little additional latency cost,
whereas moving to a higher latency operating point
requires weighing the additional task benefit against
its hardware cost. Efficient VLA inference should
therefore maximize task benefits under actual latency
constraints rather than simply minimize visual token
count.

\section{Mathematical Derivations of Differentiable Attention Gating}
\label{app:training_derivations}

\subsection{Forward Alignment}

Let $A_{ij}$ denote the original attention logit between
query $i$ and key $j$, including the original attention mask.
The corresponding attention weight is
\begin{equation}
    \alpha_{ij}^{0}
    =
    \frac{\exp(A_{ij})}
    {\sum_{\ell}\exp(A_{i\ell})}.
\end{equation}

By introducing the additive attention bias $b_j$,
the gated attention weight becomes
\begin{equation}
    \alpha_{ij}^{G}
    =
    \frac{\exp(A_{ij}+b_j)}
    {\sum_{\ell}\exp(A_{i\ell}+b_\ell)}.
\end{equation}

Using the original attention weights, this can be
rewritten as
\begin{equation}
\begin{aligned}
    \alpha_{ij}^{G}
    &=
    \frac{\exp(A_{ij})\exp(b_j)}
    {\sum_{\ell}\exp(A_{i\ell})\exp(b_\ell)}
    \\
    &=
    \frac{\alpha_{ij}^{0}\exp(b_j)}
    {\sum_{\ell}\alpha_{i\ell}^{0}\exp(b_\ell)}.
\end{aligned}
\end{equation}

According to the definition of the attention bias,
\begin{equation}
    \exp(b_j)=
    \begin{cases}
        z_j+\epsilon, & j\in\mathcal{V},\\
        1, & \mathrm{otherwise}.
    \end{cases}
\end{equation}

As the continuous selection weights approach the binary
Top-$K$ mask $\mathbf{m}$ and $\epsilon$ approaches zero,
\begin{equation}
    \lim_{\substack{\mathbf{z}\to\mathbf{m}\\
    \epsilon\to0}}
    \exp(b_j)=m_j,
\end{equation}
where non-prunable tokens are assigned $m_j=1$.

Consequently,
\begin{equation}
\begin{aligned}
    \lim_{\substack{\mathbf{z}\to\mathbf{m}\\
    \epsilon\to0}}
    \alpha_{ij}^{G}
    &=
    \frac{m_j\alpha_{ij}^{0}}
    {\sum_{\ell}m_\ell\alpha_{i\ell}^{0}}
    \\
    &=
    \begin{cases}
    \displaystyle
    \frac{\alpha_{ij}^{0}}
    {\sum_{\ell:m_\ell=1}\alpha_{i\ell}^{0}},
    & m_j=1,\\[6pt]
    0, & m_j=0.
    \end{cases}
\end{aligned}
\end{equation}

For retained queries with identical attention logits
and masks and a nonzero normalization denominator,
this expression is equivalent to removing the pruned
keys and renormalizing attention over the retained keys.

Furthermore, given the value vector $\mathbf{v}_j$,
the gated attention output is
\begin{equation}
    \mathbf{o}_i^{G}
    =
    \sum_j\alpha_{ij}^{G}\mathbf{v}_j.
\end{equation}

Under identical retained value vectors, its binary limit
satisfies
\begin{equation}
    \lim_{\substack{\mathbf{z}\to\mathbf{m}\\
    \epsilon\to0}}
    \mathbf{o}_i^{G}
    =
    \sum_{j:m_j=1}\alpha_{ij}^{H}\mathbf{v}_j
    =
    \mathbf{o}_i^{H}.
\end{equation}

Thus, attention gating recovers both the attention
distribution and the corresponding attention output
of hard pruning in the binary limit under the
stated conditions.

\subsection{Backward Differentiability}

Given the continuous selection weights
$\mathbf{z}=\operatorname{SoftTopK}(\mathbf{h},K)$,
the derivative of the attention bias with respect
to each selection weight is
\begin{equation}
    \frac{\partial b_j}{\partial z_j}
    =
    \frac{1}{z_j+\epsilon},
    \qquad j\in\mathcal{V}.
\end{equation}

By the chain rule, the gradient of the action
supervision objective $\mathcal{L}$ with respect
to the importance score $h_l$ is
\begin{equation}
\begin{aligned}
    \frac{\partial\mathcal{L}}{\partial h_l}
    &=
    \sum_{j\in\mathcal{V}}
    \frac{\partial\mathcal{L}}{\partial b_j}
    \frac{\partial b_j}{\partial z_j}
    \frac{\partial z_j}{\partial h_l}
    \\
    &=
    \sum_{j\in\mathcal{V}}
    \frac{\partial\mathcal{L}}{\partial b_j}
    \frac{1}{z_j+\epsilon}
    \frac{\partial z_j}{\partial h_l}.
\end{aligned}
\end{equation}

Since the token importance scores are generated by
$\mathbf{h}=f_{\phi}(\mathbf{X})$, the gradient with
respect to the trainable AGTP parameters is
\begin{equation}
    \nabla_{\phi}\mathcal{L}
    =
    \sum_{l=1}^{N}
    \frac{\partial\mathcal{L}}{\partial h_l}
    \nabla_{\phi}h_l.
\end{equation}

Substituting the gradient of each importance score gives
\begin{equation}
    \nabla_{\phi}\mathcal{L}
    =
    \sum_{l=1}^{N}
    \sum_{j\in\mathcal{V}}
    \frac{\partial\mathcal{L}}{\partial b_j}
    \frac{1}{z_j+\epsilon}
    \frac{\partial z_j}{\partial h_l}
    \nabla_{\phi}h_l.
\end{equation}

This establishes a differentiable path from action
supervision to the AGTP parameters through the frozen
VLA backbone, allowing token importance to be learned
directly from action prediction errors.

\section{Performance--Efficiency Trade-off}

\begin{figure}[H]
    \centering
    \includegraphics[width=0.95\columnwidth]
    {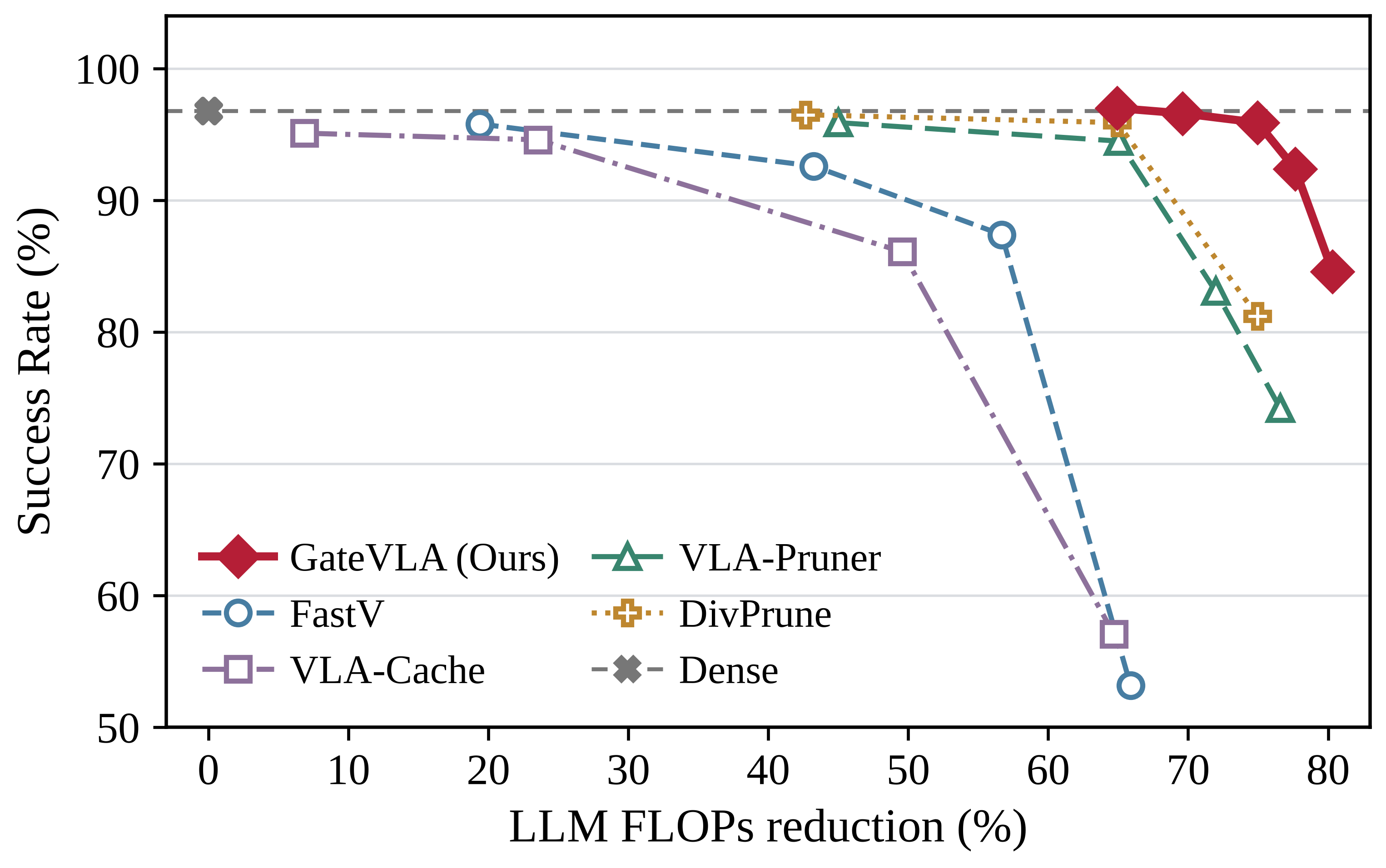}
    \caption{Success rate versus LLM FLOPs reduction on LIBERO
    using OpenVLA-OFT. InfoGainVLA maintains high success
    rates under aggressive pruning.}
    \label{fig:performance_tradeoff}
\end{figure}

Fig.~\ref{fig:performance_tradeoff} provides a visual
comparison of task performance and computational efficiency
across different pruning methods on LIBERO.
InfoGainVLA maintains higher success rates at substantial
LLM FLOPs reductions, achieving a 95.9\% average success
rate with a 75.0\% reduction in LLM FLOPs.
These results highlight the importance of exploiting the
action related value of retained visual tokens rather than
merely reducing computational redundancy.

\section{Real-World Experimental Setup}

\begin{figure}[!ht]
    \centering
    \includegraphics[width=0.95\columnwidth]
    {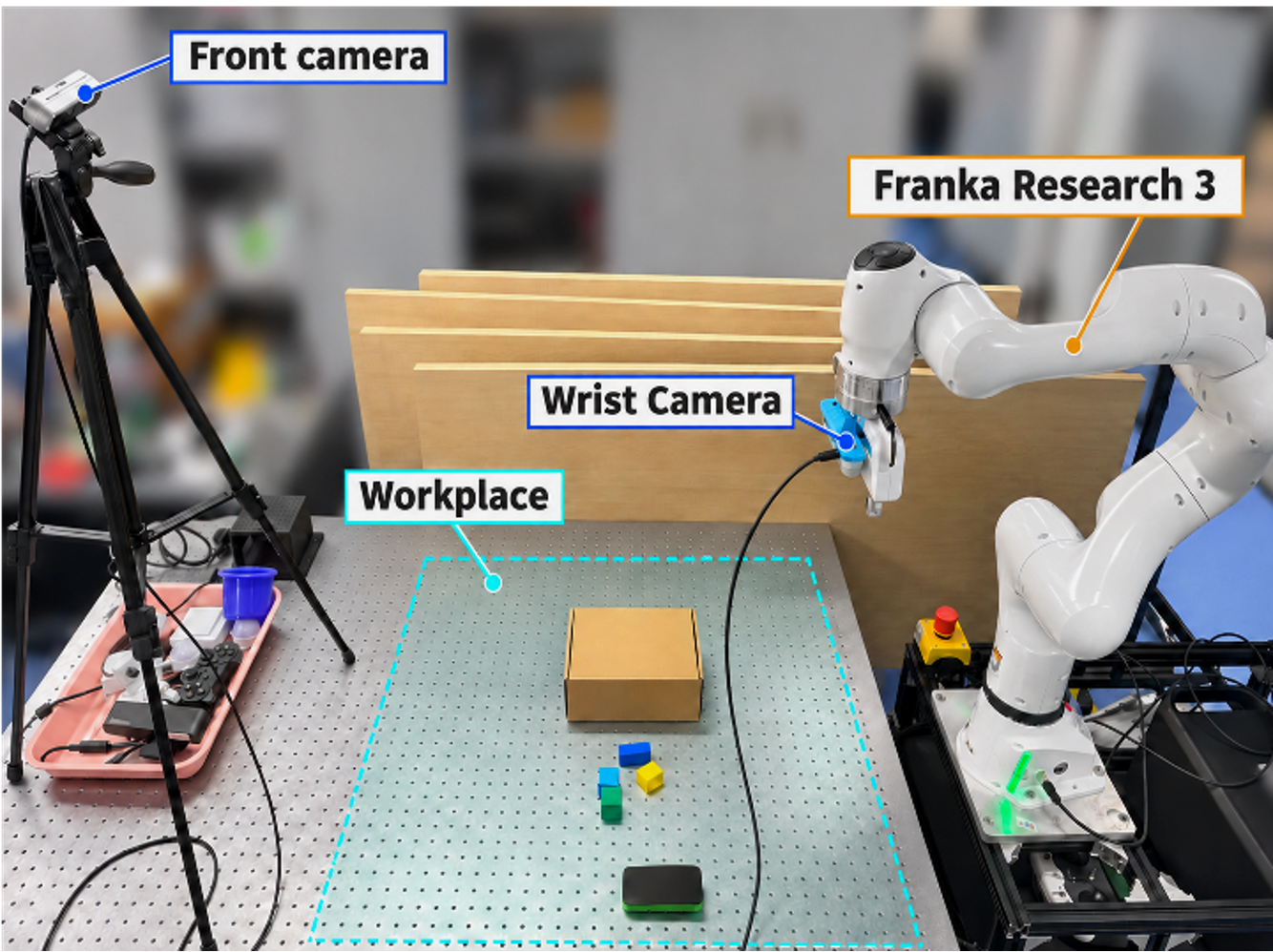}
    \caption{Real-world experimental setup with a Franka
    Research 3 robot and front-view and wrist-mounted
    cameras. The dashed region indicates the manipulation
    workspace.}
    \label{fig:experimental_setup}
\end{figure}

Fig.~\ref{fig:experimental_setup} illustrates the
physical experimental platform, consisting of a Franka
Research 3 robot, two Intel RealSense D455f cameras,
and an NVIDIA Jetson Thor computing platform.
The front camera captures global workspace information,
while the wrist-mounted camera provides local observations
around the gripper and manipulated objects.
Both the dense baseline and InfoGainVLA use the same
experimental platform and visual inputs to ensure
a consistent comparison.

\section{Additional Visualization of Multi-View Token Selection}
\label{app:token_visualization}

\begin{figure*}[!t]
    \centering
    \includegraphics[width=\textwidth]
    {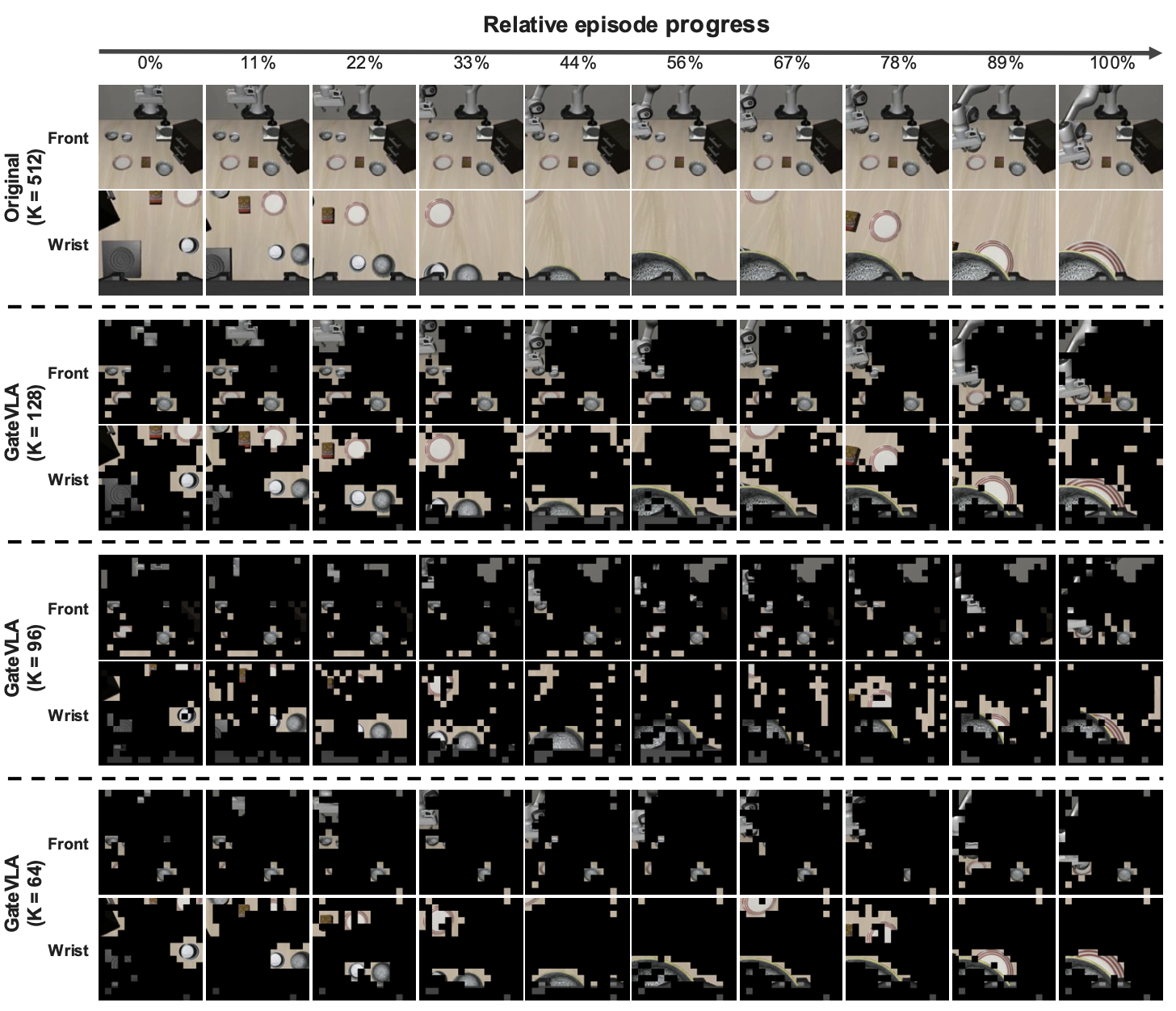}
    \caption{Visualization of multi-view token selection
    by InfoGainVLA throughout a manipulation episode under
    different visual token budgets.
    From top to bottom, the rows show the original
    observations ($K=512$) and retained visual tokens
    at $K=128$, $96$, and $64$.
    Columns represent relative episode progress from
    0\% to 100\%.
    Black regions indicate pruned tokens.}
    \label{fig:appendix_token_progress}
\end{figure*}

Fig.~\ref{fig:appendix_token_progress} further illustrates
the dynamic token selection of InfoGainVLA throughout a
manipulation episode under different visual token budgets.
As manipulation progresses, InfoGainVLA adaptively prioritizes
task-relevant regions across the front and wrist views.
Even under increasingly constrained budgets, InfoGainVLA
continues to retain visual information associated with
the manipulated object, target region, and robot gripper.
These visualizations illustrate the ability of InfoGainVLA
to exploit complementary visual information across
different stages of manipulation.

\end{document}